\pdfoutput=1
\documentclass[10pt,twocolumn,letterpaper]{article}

\usepackage[pagenumbers]{cvpr}
\def\arxivversion{}                 %
\newcommand{\suppname}{appendix}   %

\usepackage{cuted} %

\usepackage{currfile} %
\usepackage{colortbl}
\usepackage{multirow}
\usepackage{tabularx}
\newcolumntype{C}{>{\centering\arraybackslash}X}
\newcolumntype{R}{>{\raggedleft\arraybackslash}X}
\definecolor{oursrow}{RGB}{226,232,250}

\usepackage{caption} %

\definecolor{cvprblue}{rgb}{0.21,0.49,0.74}
\usepackage[pagebackref,breaklinks,colorlinks,allcolors=cvprblue]{hyperref}
\usepackage{accsupp}
\usepackage{pifont} %
\usepackage{fontawesome5}
\newlength{\ldlinkw}

\def\confName{CVPR}
\def\confYear{2027}

\newcommand{\loopdrivelogo}{%
  \BeginAccSupp{method=escape,ActualText={LoopDrive}}%
  \raisebox{-0.18em}{\includegraphics[height=0.95em]{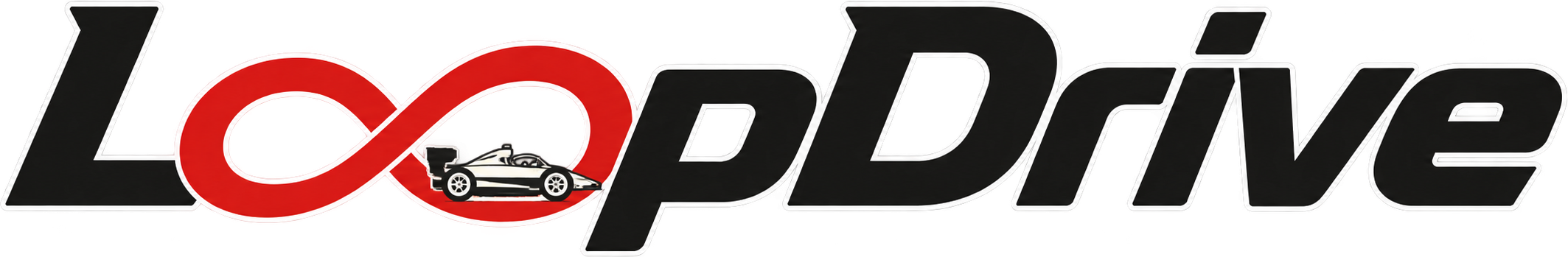}}%
  \EndAccSupp{}}
\newlength{\affillogoh}
\newcommand{\affillogo}[2][1]{\raisebox{-0.5\height}{\includegraphics[height=#1\affillogoh]{#2}}}
\newcommand{\affillogostrip}{\makebox[\textwidth]{%
\affillogo[0.85]{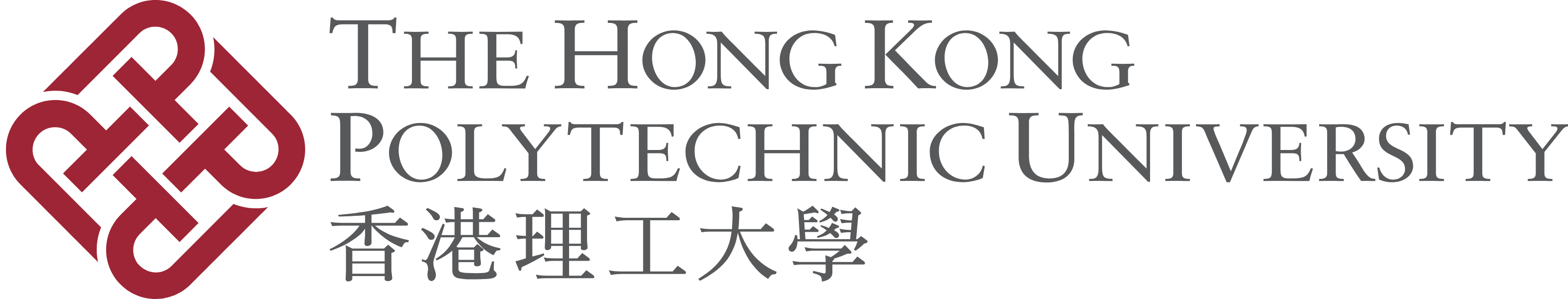}\hfill
\affillogo{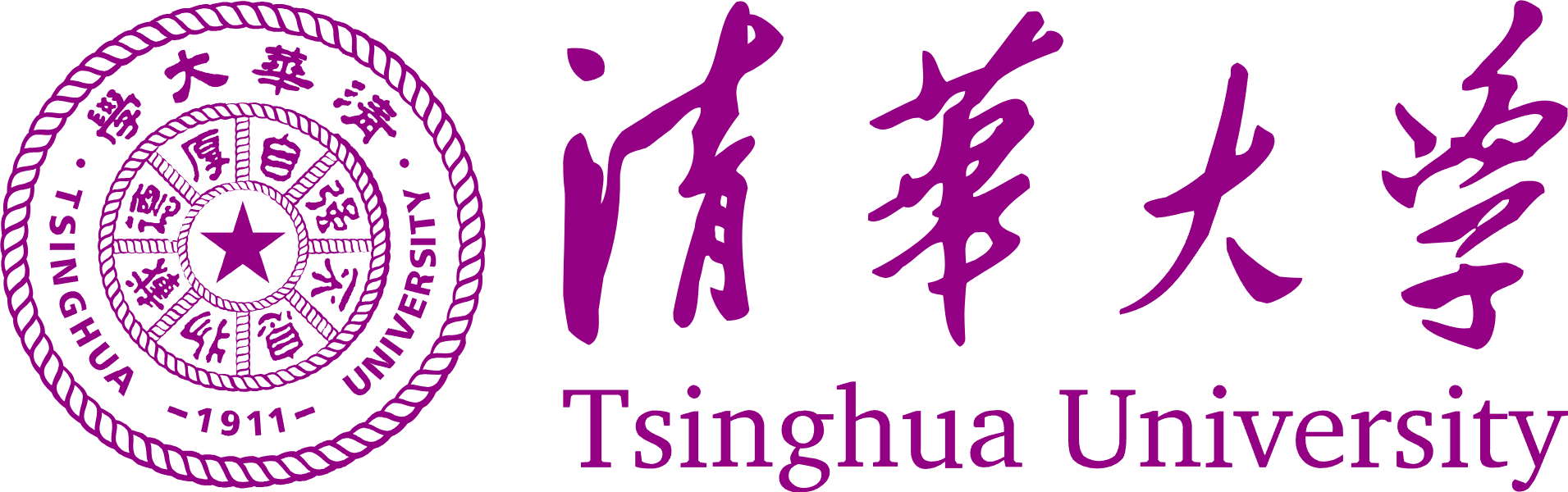}\hfill
\affillogo{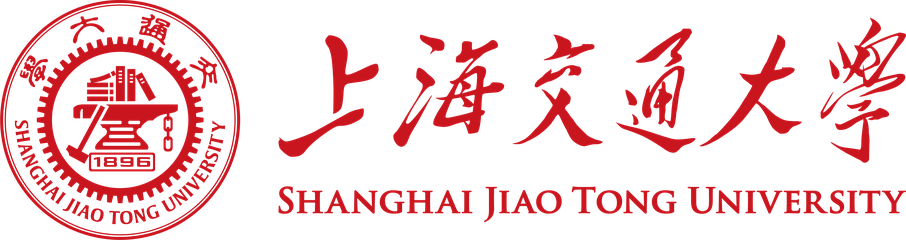}\hfill
\affillogo[1.05]{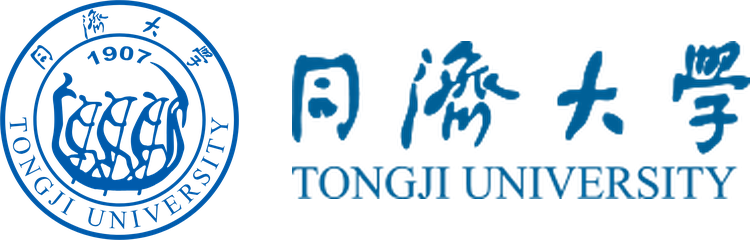}\hfill
\affillogo{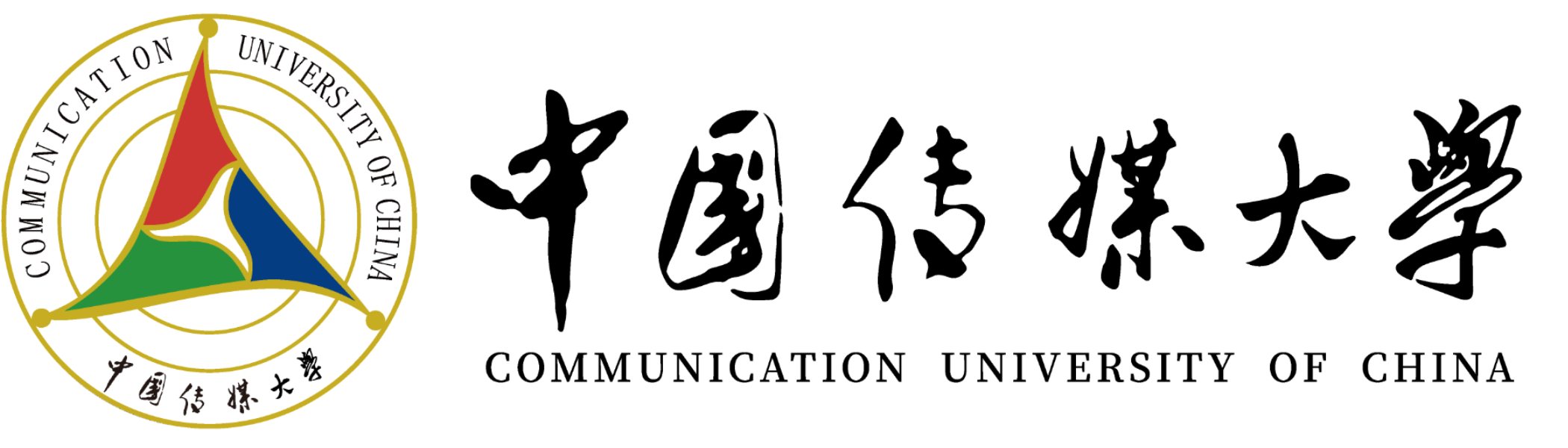}\kern-1.6pt\hfill %
\affillogo{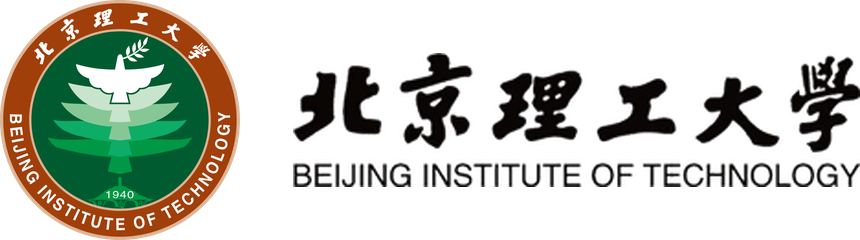}\hfill
\affillogo[0.8]{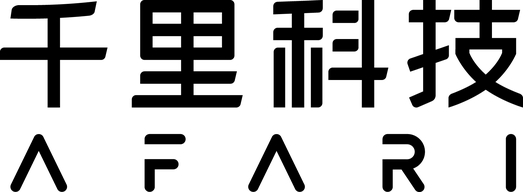}}}
\title{\texorpdfstring{\loopdrivelogo}{LoopDrive}: Compact End-to-End Autonomous Driving \\with Selectively Looped Transformers}
\hypersetup{pdftitle={LoopDrive: Compact End-to-End Autonomous Driving with Selectively Looped Transformers}}

\author{%
Haodi Weng$^{1,6,*}$ \quad
Bohan Li$^{2,6,*}$ \quad
Tong Zhao$^{3,6,*}$ \quad
Dongcheng Luo$^{4,6,*}$ \quad
Zhenxin Diao$^{5,6,*}$ \\
Xiwu Chen$^{6}$ \quad
Feiyang Tan$^{6}$ \quad
Hangning Zhou$^{6}$ \quad
Hao Zhao$^{7,\textrm{\ding{41}}}$ \\[4pt]
\small
\begin{tabular}{c}
$^{1}$The Hong Kong Polytechnic University \quad
$^{2}$Shanghai Jiao Tong University \quad
$^{3}$Tongji University \\
$^{4}$Communication University of China \quad
$^{5}$Beijing Institute of Technology \quad
$^{6}$Afari Intelligent Drive \quad
$^{7}$Tsinghua University \\[1pt]
{\footnotesize $^{*}$Work done during an internship at Afari Intelligent Drive. \quad \ding{41}\,Corresponding author.} \\
{\footnotesize Contact: Haodi Weng (\href{mailto:hello@vweng.org}{hello@vweng.org}), Hao Zhao (\href{mailto:zhaohao@air.tsinghua.edu.cn}{zhaohao@air.tsinghua.edu.cn})}
\end{tabular} \\[3pt]
\normalsize\settowidth{\ldlinkw}{\faGlobe\,Project Page}\makebox[\ldlinkw][r]{\href{https://victorvv-1024.github.io/LoopDrive/}{\faGlobe\,Project Page}}\quad\textbar\quad\makebox[\ldlinkw][l]{\href{https://github.com/AFARI-Research/LoopDrive}{\faGithub\,Code}}
}

\makeatletter
\def\@maketitle{%
  \newpage
  \null
  \vskip -0.1in
  \begin{center}
    {\Large \bf \@title \par}
    \vspace*{11pt}
    {\large \lineskip .5em
      \begin{tabular}[t]{c}\@author\end{tabular}\par}
    \vspace*{6pt}
  \end{center}}
\makeatother

\begin{document}
\AddToShipoutPicture*{%
  \AtPageUpperLeft{%
    \put(\LenToUnit{0.5\paperwidth},\LenToUnit{-0.62in}){\makebox[0pt][c]{\affillogostrip}}%
  }%
}
\twocolumn[{%
  \renewcommand\twocolumn[1][]{##1}%
  \maketitle
  \renewenvironment{strip}{}{}%
  \begin{strip}
\centering

\includegraphics[width=\linewidth]{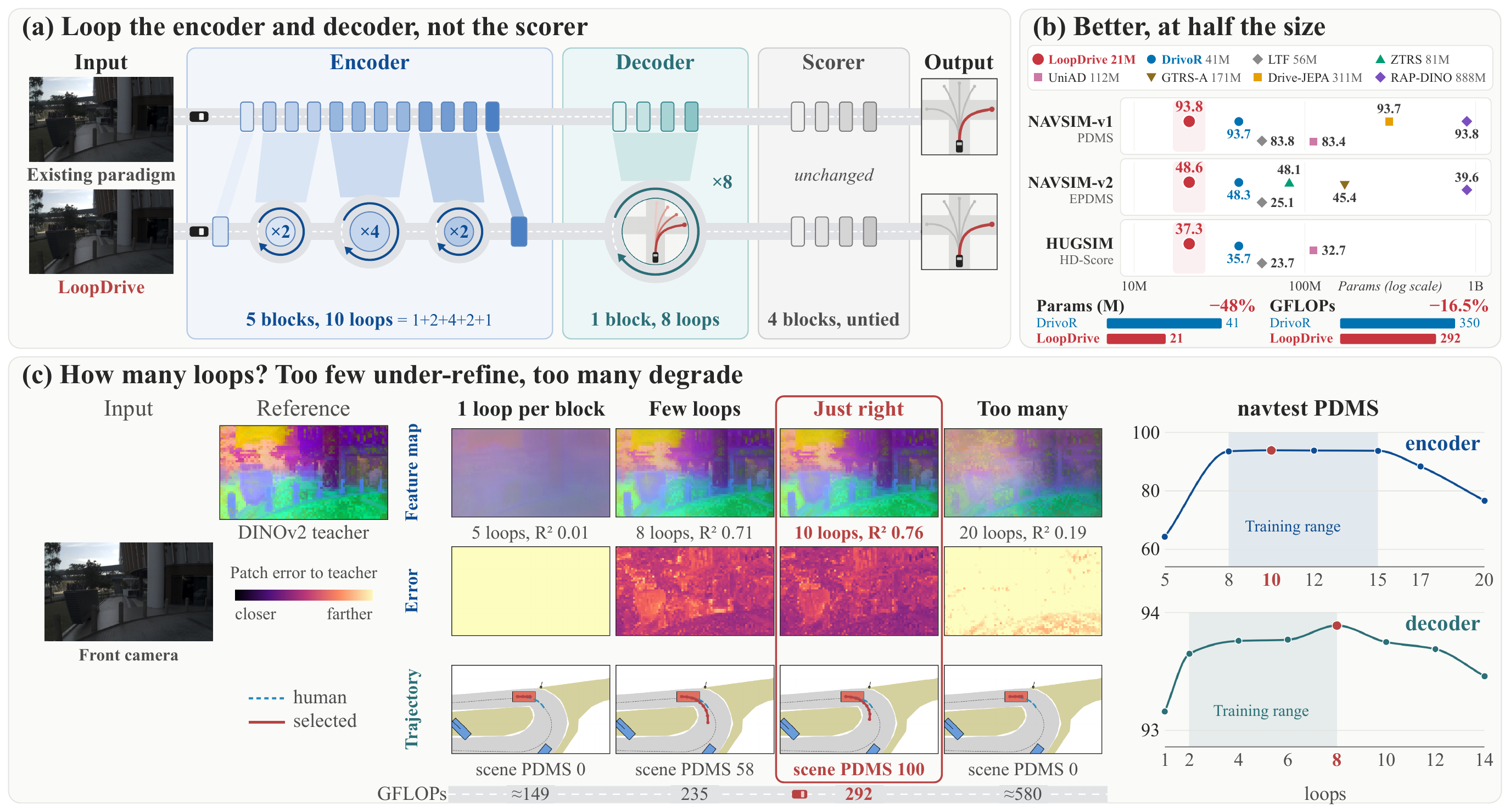}

\captionof{figure}{
\textbf{LoopDrive replaces depth with loops where looping helps driving.}
(a) LoopDrive repeatedly applies shared encoder and decoder blocks, using 10 and 8 total loops by default, while keeping the scorer untied.
(b) On NAVSIM-v1, NAVSIM-v2, and HUGSIM, it scores higher than DrivoR~\cite{drivor} with 48\% fewer parameters and 16.5\% fewer GFLOPs, and matches or exceeds every other method shown while being the smallest. Params are on a log scale.
(c) Features, patch errors to the teacher, and trajectories from one front-camera scene at different loop counts. 
Too few loops under-refine and too many degrade. Right: \texttt{navtest} PDMS over all scenes; shading marks training ranges.\looseness=-1
}

\label{fig:teaser}

\end{strip}%
  \vspace{0.8em}%
}]
\begin{abstract}
End-to-end autonomous driving increasingly relies on Transformer architectures, yet their growing parameter count and inference cost remain major obstacles to real-time deployment.
We investigate whether looped Transformers, which reuse a small set of blocks across computation steps, can reduce model size and inference cost without sacrificing driving performance.
Taking a strong Transformer-based driving architecture as our testbed, we systematically introduce looping into its perception, trajectory generation, and trajectory scoring modules.
We find that looping is effective for perception and trajectory generation, reducing model size and computation while retaining competitive driving performance.
Surprisingly, the same strategy does not help the trajectory scorer and slightly lowers driving performance.
This asymmetry may reflect the nature of the underlying computation:
perception and trajectory generation iteratively refine representations,
whereas scoring involves several different judgments that a single
shared block may not serve equally well.
We further find that directly adapting a pretrained vision backbone to a looped architecture yields worse driving performance than distilling it first.
We therefore adopt a two-stage training strategy: first distilling pretrained DINOv2 features into the looped encoder, then adapting it to driving with lightweight LoRA parameters while keeping the distilled backbone frozen.
Together, these findings lead to LoopDrive, a compact end-to-end driving architecture with selectively looped Transformers that achieves a better model-size--compute--performance trade-off.
Beyond model compression, our study reveals that the benefit of looping depends on each module's computational role, providing a practical principle for designing compact autonomous driving models.
\end{abstract}    
\section{Introduction}
\label{sec:intro}

Transformer-based architectures are prevalent in end-to-end autonomous driving~\cite{uniad,vad,transfuser,drivetransformer,drivor}, providing a flexible interface for perception, trajectory generation, and decision making. 
However, this flexibility comes with a growing computational footprint: recent planners build on large image encoders~\cite{gtrs,rap,drivejepa}, whose parameter count and computation are hard to fit into the real-time budget of an on-board system~\cite{paradrive}.
Recent scaling studies further highlight the trade-off between driving performance, model size, and inference-time computation~\cite{waymo_scaling}.
Looped Transformers offer an alternative by repeatedly applying a shared block, replacing architectural depth with recurrent computation~\cite{ut,albert,saunshi2025reasoning,huginn}.
Recent vision models use a few looped blocks in place of a much deeper stack for visual recognition~\cite{raptor}, multi-view 3D reconstruction~\cite{dejaview}, image generation~\cite{loopeddit}, and vision-language modeling~\cite{loopvl}. 
In end-to-end driving, however, Transformer modules serve different computational roles.
This raises a question: \textit{which modules can be looped to reduce
model size and computational cost without compromising driving performance?}

A key finding of our study is that \emph{not every Transformer in a driving system should be looped}.
We investigate shared recurrent computation in the three major components shown in~\cref{fig:teaser}(a): perception, trajectory generation, and trajectory scoring.
In perception, successive blocks progressively transform image tokens and aggregate scene information into compact driving representations~\cite{drivor}, making the computation naturally amenable to iterative feature refinement.
Similarly, trajectory generation iteratively refines trajectory queries by attending to the same scene context.
As illustrated in~\cref{fig:teaser}(c), looping progressively refines visual features and candidate trajectories, but too few iterations leave them under-refined and too many can degrade them.
The scoring module serves a different role.
Its purpose is not to refine a common representation, but to preserve and amplify subtle differences among many closely related trajectory candidates in order to rank them correctly.
Such fine-grained discrimination may benefit less from the iterative-refinement bias of a shared block.
We therefore loop perception and trajectory generation while retaining separate scorer blocks, as shown in~\cref{fig:teaser}(a).

Looping the perception encoder, however, requires adapting a pretrained backbone to a recurrent architecture.
The perception encoder in DrivoR~\cite{drivor} is not trained from scratch: it builds on a pretrained DINOv2 Vision Transformer~\cite{dinov2,vit} and introduces camera-aware register tokens to compress thousands of image tokens into a compact scene representation.
We find that directly adapting this pretrained backbone to a looped architecture yields worse driving performance than distilling it first, motivating a two-stage training strategy.
In the first stage, we distill the pretrained ViT's representations into the looped perception encoder on ImageNet~\cite{imagenet}.
In the second stage, we keep the distilled encoder weights frozen and adapt it to driving with LoRA~\cite{lora}, preserving the distilled features while allowing task-specific specialization, and loop its blocks to progressively refine the scene representation.

Building on these findings, we introduce \textbf{LoopDrive}, a compact end-to-end driving architecture with selectively looped Transformers.
As shown in~\cref{fig:teaser}(b), LoopDrive offers a better trade-off between model size, computational cost, and driving performance.
Across three benchmarks, it maintains competitive driving performance with 48\% fewer parameters and 16.5\% less computation than DrivoR.
Our ablations further examine the roles of selective looping,
two-stage training, and recurrence design in achieving this performance.

Our contributions are threefold:
\begin{itemize}
    \item We study looping across the perception, trajectory generation, and trajectory scoring modules of an end-to-end driving planner, leading to LoopDrive.
    \item We develop a two-stage training strategy that distills a pretrained ViT into a looped encoder and adapts it to driving with LoRA.
    \item LoopDrive achieves strong driving performance across three benchmarks with fewer parameters and less computation.
\end{itemize}
\section{Related Work}\label{sec:related}
\textbf{End-to-end driving.}
End-to-end driving has progressed from early imitation learning~\cite{ldadd_bojarski,ldadd_cil,ldadd_chauffeurnet,ldadd_lbc,ldadd_lav,ldadd_neat,ldadd_tcp,ldadd_interfuser,ldadd_stp3} to Transformer planners built on query-based perception and forecasting~\cite{ldadd_detr,ldadd_bevformer,ldadd_perceiverio,ldadd_mtr}.
These include modular stacks~\cite{uniad,vad,vadv2,paradrive,drivetransformer}, vision-language planners~\cite{drivevlm,emma,recogdrive,alpamayor1,ldadd_drivelm,ldadd_lmdrive,ldadd_languagempc,ldadd_simlingo,ldadd_impromptu,ldadd_diffvla,ldadd_hintad,s4driver,nord,fastddrive,autovla}, and world models~\cite{law,simwam,ldadd_gaia1,gaia2,vavim_vavam,ldadd_drivedreamer,ldadd_drivewm,ldadd_omninwm,sheng2026explorevla,wang2025adawm}, the latter supported by neural simulation and 4D scene reconstruction~\cite{ldadd_unisim,ldadd_dggt,zhao2026drive2gauss}.
On NAVSIM~\cite{navsim}, Transformers serve as perception encoders, often pretrained ViTs~\cite{transfuser,vit,ldadd_dino,ldadd_mae,dinov2,rap,drivor,drivejepa}; generation decoders that refine candidate trajectories~\cite{ipad,diffusiondrive,meanfuser,fpddrive,drivor}; and scoring decoders that rate candidates against the scene~\cite{hydramdp,hydramdppp,gtrs,ztrs,drivesuprim,sparsedrivev2,drivor,versatile_scoring,ldip}, typically supervised by the PDM metrics~\cite{pdmclosed,navsim}.
These components keep growing, with ViT-H or ViT-L encoders~\cite{rap,gtrs,drivejepa}, billion-parameter vision-language and world models~\cite{emma,recogdrive,simwam}, and simulated training data~\cite{simscale}.
Other work explores teacher- or language-guided training~\cite{terratransfer,drivezero,lead,pan2024vlp} and lightweight trajectory postprocessing~\cite{eco}.
To reduce this cost, efficient designs parallelize tasks~\cite{paradrive}, sparsify the scene or attention~\cite{sparsedrive,sparsedrivev2,wayformer}, generate trajectories in one step~\cite{meanfuser,feasibleflow}, or use fewer visual tokens and lighter ViTs~\cite{triplane,drivor,flex,registers,ldadd_dynamicvit,tome,ldadd_fastvit}.
These efficiency strategies do not directly address parameter sharing across network depth, although trajectory decoders are reused across refinement or denoising steps~\cite{ipad,diffusiondrive}.
We study whether the perception encoder, trajectory decoder, and scorer can each be replaced by a looped block to reduce model size and inference cost.

\noindent\textbf{Efficient and looped Transformers.}
Efficient vision Transformers reduce the cost of each layer by pruning or merging tokens~\cite{ldadd_dynamicvit,tome} or by hybrid convolutional designs~\cite{ldadd_fastvit}, but keep separate parameters for every layer.
Looped Transformers instead apply one block repeatedly in place of a stack of distinct layers.
Universal Transformers~\cite{ut} loop a block with a learned halting step~\cite{ldadd_act}, ALBERT~\cite{albert} shares one block across all layers to shrink a language model, and related models treat depth as a fixed-point iteration~\cite{deq} or a continuous-time flow~\cite{ldadd_neuralode}.
Recent work shows that a looped model nearly matches a deeper one on reasoning~\cite{saunshi2025reasoning}, keeps improving with more test-time iterations~\cite{huginn}, and can adapt its number of loops per input, per token, or per compute budget~\cite{ldadd_pondernet,mor,loopformer}.
In vision, weight-tied iteration has long been used for recognition~\cite{ldadd_rcnn} and optical flow~\cite{raft}, and recent looped models match or surpass much larger non-looped ones in multi-view 3D reconstruction~\cite{dejaview}, image generation~\cite{loopeddit}, and vision-language modeling~\cite{loopvl}.
Closest to our setting, RD-VLA~\cite{rdvla} loops the action head of a vision-language-action model.
To our knowledge, we are the first to study looping across the perception, generation, and scoring modules of an end-to-end driving planner.

\noindent\textbf{Looping pretrained models.}
Pretrained networks have been converted into looped ones by sharing blocks with per-loop low-rank adapters~\cite{relaxedrecursive,lora}, retrofitting recurrence~\cite{mcleish2025retrofitted,etd}, looping a frozen model without training~\cite{trainingfreeloop,polar,recirculation}, or looping a new block on top of a pretrained encoder~\cite{dejaview}, but these models have been evaluated only on their original tasks.
Following RAPTOR~\cite{raptor} and knowledge distillation~\cite{hinton2015kd,ldadd_fitnets,ldadd_deit,ldadd_tinyvit}, we distill DINOv2~\cite{dinov2} into looped blocks on ImageNet~\cite{imagenet} and then adapt them to driving with LoRA~\cite{lora}.\looseness=-1
\begin{figure*}[t]
  \centering
  \includegraphics[width=\linewidth]{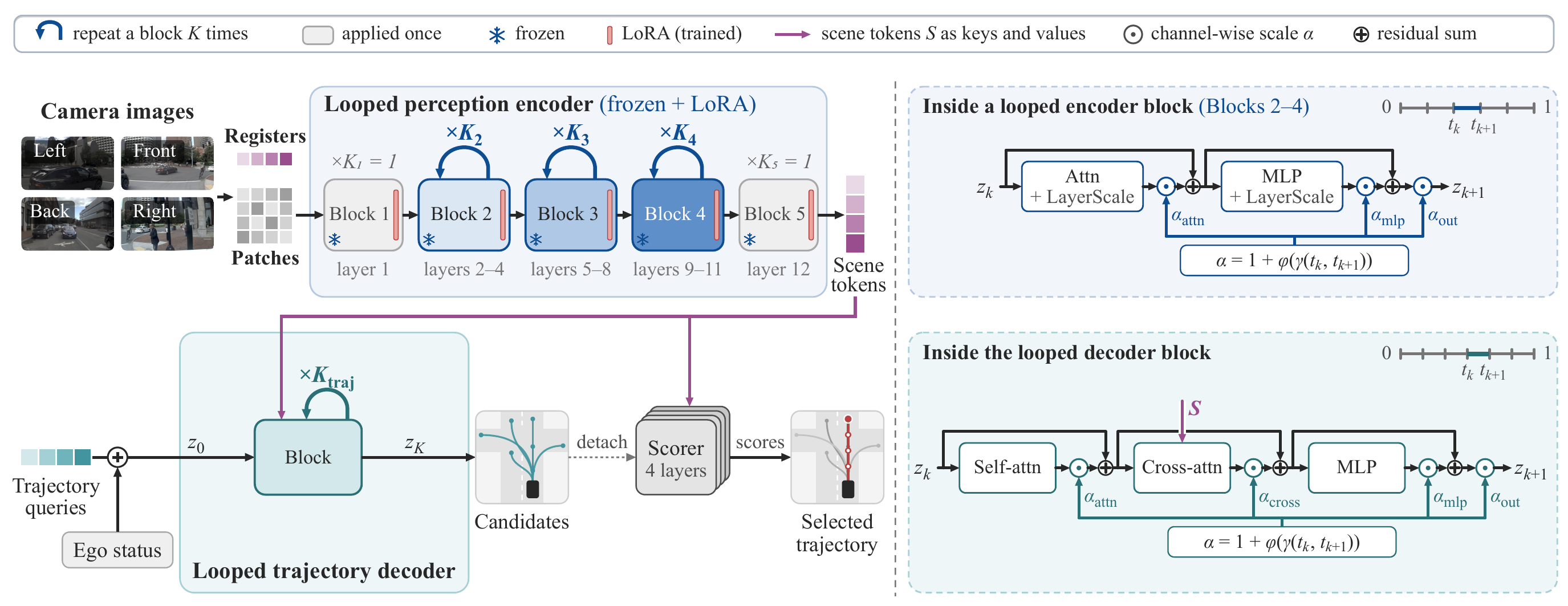}
  \caption{\textbf{Overview of LoopDrive.}
    LoopDrive loops DrivoR's perception encoder and trajectory decoder.
    \emph{Left:} the full pipeline.
    In the top row, patch tokens from each camera image and the corresponding camera registers pass through five blocks distilled from a pretrained ViT.
    All five blocks are adapted with LoRA, with their distilled weights kept frozen.
    The first and last blocks are applied once, while the middle three are applied repeatedly.
    The registers are then projected into the scene tokens $\mathbf{S}$.
    In the bottom row, the ego status is added to the trajectory queries to form $\mathbf{z}_0$.
    One decoder block, applied $K_{\text{traj}}$ times, refines them with $\mathbf{S}$ as keys and values and decodes them into candidate trajectories.
    The scorer scores the detached candidates, and the highest-scoring one is executed.
    \emph{Right:} one loop step inside a looped block.
    The top row shows encoder Blocks 2--4, and the bottom row shows the decoder block.
    The loop steps split $[0,1]$ into consecutive intervals.
    At step $k$, every sub-layer output and the block output are scaled channel-wise by $\boldsymbol{\alpha}$, computed from its interval $(t_k,t_{k+1})$.\looseness=-1}
  \label{fig:overview}
\end{figure*}
\section{Method}\label{sec:method}

\subsection{Preliminaries}
\label{sec:prelim}

We build on DrivoR~\cite{drivor}, a generate-then-select planner.
Given images from $N{=}4$ cameras and the ego status $\mathbf{s}$ (pose, velocity, acceleration, and driving command), it generates $M$ candidate trajectories $\{\tau_i\}_{i=1}^{M}$ of 8 poses over 4\,s, scores every candidate, and executes the highest-scoring one.
Three Transformer stacks implement this pipeline.
Its \emph{perception encoder} is a DINOv2 ViT-S with $L{=}12$ blocks~\cite{dinov2}, adapted with LoRA~\cite{lora}; it processes each camera image together with 16 learnable camera registers, which are projected into the scene tokens $\mathbf{S}\in\mathbb{R}^{(4\cdot 16)\times d}$.
The \emph{trajectory decoder} updates $M{=}64$ learnable queries, with an ego embedding added, through $L{=}4$ blocks, each comprising self-attention, cross-attention to $\mathbf{S}$, and an MLP, and decodes them into the candidates.
The \emph{scorer} embeds each detached candidate as a query, updates the queries with $L{=}4$ blocks of the same form, and predicts the PDM sub-scores~\cite{navsim}, whose weighted sum ranks the candidates.
The decoder is trained to imitate the human trajectory, and the scorer to regress the sub-scores computed by the PDM oracle.
In every stack, the blocks share the same form but have separate parameters.

\subsection{Selective Looping across Driving Modules}
\label{sec:hypothesis}
Since the blocks within each DrivoR stack share one form, each stack could in principle be replaced by a single looped block.
The three stacks, however, compute different things, so we state one hypothesis per stack.
\emph{(1) Perception:} a looped encoder can iteratively refine visual features while preserving the scene information needed for driving.
\emph{(2) Generation:} a shared decoder can iteratively refine the trajectory queries, as each decoder block already performs one round of reading the scene and updating the candidates.
\emph{(3) Scoring:} a shared scorer can reliably distinguish similar candidates, as judging a candidate also proceeds in rounds of querying the scene with the current candidate embeddings.
Our ablations (Sec.~\ref{sec:exp_ablation}) support looping the perception encoder and trajectory decoder, but show no improvement in driving performance from looping the scorer over its native untied counterpart.
LoopDrive therefore loops the encoder and the decoder and keeps DrivoR's untied scorer blocks (Fig.~\ref{fig:overview}).

\subsection{Looped Architecture and Two-Stage Training}
\label{sec:arch}

\noindent\textbf{Interval-conditioned recurrence.}
A looped block $f_\theta$ updates a state $\mathbf{z}$, the tokens being refined, while reading a context $\mathbf{c}$ that it does not change.
Applied $K$ times, it splits the unit interval evenly with $t_k=k/K$ and computes
\begin{equation}
  \mathbf{z}_{k+1} = f_{\theta}\big(\mathbf{z}_k,\mathbf{c};\,t_k,t_{k+1}\big),
  \quad k=0,\dots,K{-}1.
  \label{eq:loop}
\end{equation}
Conditioning on the interval $(t_k,t_{k+1})$ instead of the step index tells each step how far the computation has progressed regardless of $K$, so one set of weights covers a range of $K$ that can be chosen at inference~\cite{dejaview,loopformer}.

Following prior work~\cite{dejaview}, each looped block is a pre-norm Transformer block of attention and MLP sub-layers whose updates are conditioned on the interval through channel-wise scales $\boldsymbol{\alpha}$:
\begin{equation}
  \begin{aligned}
    \mathbf{z}' &= \mathbf{z}_k + \boldsymbol{\alpha}_{\text{attn}} \odot \mathrm{Attn}\big(\mathrm{LN}_1(\mathbf{z}_k)\big), \\
    \mathbf{z}'' &= \mathbf{z}' + \boldsymbol{\alpha}_{\text{mlp}} \odot \mathrm{MLP}\big(\mathrm{LN}_2(\mathbf{z}')\big), \\
    \mathbf{z}_{k+1} &= \boldsymbol{\alpha}_{\text{out}} \odot \mathbf{z}'',
  \end{aligned}
  \label{eq:block}
\end{equation}
where LN is layer normalization and $\odot$ is channel-wise multiplication broadcast over tokens.
All scales of a block are generated by a separate small MLP $\phi$,
$\boldsymbol{\alpha} = \mathbf{1} + \phi\big(\gamma(t_k,t_{k+1})\big)$,
where $\gamma$ concatenates the sinusoidal embeddings of $t_k$
and $t_{k+1}$~\cite{dejaview}.
The output layer of $\phi$ is zero-initialized, so every step initially computes the unconditioned block.

\noindent\textbf{Variable step count.}
We train one set of weights to serve a whole range of step counts, so that the count becomes a compute knob chosen at inference.
During training, the count $K$ of every looped block is redrawn from its range $[K_{\min},K_{\max}]$ at each iteration, and the block is applied along the corresponding partition of Eq.~\eqref{eq:loop}.
At inference, each count can be set to any value within its trained range, so a single trained model trades computation for accuracy without retraining.

\begin{figure*}[t]
  \centering
  \includegraphics[width=\linewidth]{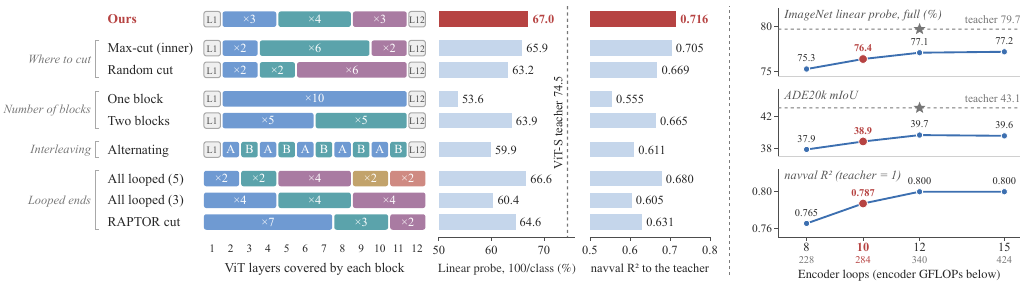}
  \caption{\textbf{Choosing and distilling the looped encoder.}
  \emph{Left:} looped structures, each distilled from DINOv2 ViT-S for one ImageNet epoch with the same recipe.
  Bars on the left show the ViT layers covered by each block; a block covering $n$ layers is looped $n$ times, and grey blocks are applied once.
  ImageNet linear probe: top-1 accuracy of a linear classifier trained on 100 images per class (dashed line: teacher under the same protocol).
  \emph{Right:} our structure after full distillation, at different encoder loop counts (GFLOPs per sample of the encoder alone, without driving LoRA, below each count), probed frozen at the camera resolution with a linear classifier trained on the full ImageNet training set and a linear segmentation head on ADE20k; the star and dashed line mark the teacher (12 layers, 340 GFLOPs).
  $R^2$: token-wise $R^2$ of the final patch tokens with respect to the teacher on navval scenes.}
  \label{fig:structure}
\end{figure*}

\noindent\textbf{First stage: looped perception via distillation.}
The perception encoder replaces DrivoR's twelve ViT blocks with five looped blocks (\cref{fig:structure} (left)), each initialized from one ViT layer and replacing a contiguous segment of the original depth.
Each is a ViT block, that is, Eq.~\eqref{eq:block} with LayerScale~\cite{cait} applied to the attention and MLP outputs, and reads no context.
For camera $n$, the patch tokens, the 16 camera registers, and the ViT's own class and register tokens form the initial state $\mathbf{z}^{(n)}_0$, which the five blocks $f_1,\dots,f_5$ process in sequence:
\begin{equation}
  \mathbf{z}^{(n)} =
  \big(f_5^{K_5} \circ f_4^{K_4} \circ f_3^{K_3}
  \circ f_2^{K_2} \circ f_1^{K_1}\big)
  \big(\mathbf{z}^{(n)}_0\big),
  \label{eq:encoder}
\end{equation}
where $f_b^{K}$ applies block $b$ $K$ times following Eq.~\eqref{eq:loop}.
The first and last blocks are applied once ($K_1 = K_5 = 1$), and during training $K_2$, $K_3$, and $K_4$ are drawn uniformly from their ranges.
As in DrivoR, the camera registers of the four cameras are then projected to the scene tokens,
\begin{equation}
  \mathbf{S} = \mathrm{Proj}\big(\big[\mathbf{z}^{(1)}_{\text{reg}};\dots;\mathbf{z}^{(4)}_{\text{reg}}\big]\big),
  \label{eq:scene}
\end{equation}
where $\mathbf{z}^{(n)}_{\text{reg}}$ denotes the 16 camera registers of $\mathbf{z}^{(n)}$ and $\mathrm{Proj}$ is a linear projection.

We distill the looped encoder from a frozen
DINOv2 teacher on ImageNet.
Each block first learns to approximate its corresponding teacher segment, after which the blocks are connected and jointly distilled, following~\cite{raptor}.
The distillation loss measures the relative error between student and
teacher representations at intermediate states and at the final output.

\noindent\textbf{Recurrent generation with untied scoring.}
The trajectory decoder replaces DrivoR's four blocks with a single looped block, so that each application performs one round of reading the scene and refining the candidates.
As in DrivoR, the block extends Eq.~\eqref{eq:block} with a
cross-attention sub-layer between the self-attention and MLP sub-layers.
This sub-layer has its own scale $\boldsymbol{\alpha}_{\text{cross}}$
and uses the current trajectory states as queries and the scene tokens
$\mathbf{S}$ as keys and values.
The trajectory queries, with the ego embedding added, form the initial state $\mathbf{z}_0$; the block is applied $K_{\text{traj}}$ times following Eq.~\eqref{eq:loop}, and its final state is decoded into the candidates:
\begin{equation}
  \{\tau_i\}_{i=1}^{M} = \mathrm{Head}\big(f_\theta^{K_{\text{traj}}}(\mathbf{z}_0,\mathbf{S})\big),
  \label{eq:decoder}
\end{equation}
where $\mathrm{Head}$ is a LayerNorm followed by an MLP.
The scorer keeps DrivoR's four untied blocks and score heads: each detached candidate is embedded as a query, refined by the four blocks while reading $\mathbf{S}$, and mapped to its sub-scores.\looseness=-1

\noindent\textbf{Second stage: end-to-end driving.}
The full planner is then trained end to end on driving data with DrivoR's losses~\cite{drivor}.
The distilled encoder blocks, including their step conditioning, stay frozen; we adapt them with LoRA~\cite{lora} in the attention and MLP sub-layers, initialized to zero so that driving training starts from the distilled encoder.
The looped decoder and the scorer are trained from scratch.
\cref{tab:ablation}(b) compares this with fully fine-tuning the encoder.

\providecommand{\suppname}{supplementary material}
\section{Experiments}
\label{sec:exp}

\noindent\textbf{Experimental setup.}
We use the four cameras (front, front left, front right, and back) as input.
The perception encoder is distilled from DINOv2 ViT-S~\cite{dinov2}.
During training, the loop counts of the three middle blocks are sampled
uniformly from $K_2\in[2,4]$, $K_3\in[2,5]$,
and $K_4\in[2,4]$.
The first and last blocks are applied once ($K_1=K_5=1$).
Thus, the encoder uses
$K_{\text{enc}}=\sum_{b=1}^{5}K_b\in[8,15]$
block applications in total.
The encoder blocks are frozen and adapted to driving with LoRA of rank 32~\cite{lora}.
The trajectory decoder loops a single block of width 256 with $K_{\text{traj}}\in[2,8]$, sampled during training from a Beta$(2,1)$ distribution.
The scorer keeps DrivoR's four blocks; its looped variant, a single block with $K_{\text{score}}\in[2,8]$, is studied in Sec.~\ref{sec:exp_ablation}.
All other components and losses follow DrivoR~\cite{drivor}.
We train LoopDrive on PPU-ZW810E using AdamW~\cite{adamw} with a learning rate of $2\times10^{-4}$, a 10\% linear warm-up, cosine annealing, and a total batch size of 64.
For NAVSIM-v1, we follow DrivoR~\cite{drivor} and train for 25 epochs with its additional long-horizon trajectory target; NAVSIM-v2 models and ablations are trained for 20 epochs.
Unless stated otherwise, we use $(K_2,K_3,K_4)=(2,4,2)$, giving $K_{\text{enc}}=1+2+4+2+1=10$, and $K_{\text{traj}}=8$.

\subsection{Distilling the looped encoder}
\label{sec:exp_distill}

\noindent\textbf{Choosing the looped structure.}
We compare alternative looped structures by distilling DINOv2 ViT-S on ImageNet-1k~\cite{imagenet}, with the details provided in \cref{sec:supp_implementation}.
As shown in~\cref{fig:structure} (left), contiguous segments outperform alternating blocks, and retaining more distinct blocks improves accuracy.
Keeping the first and last layers outside the loops further improves performance.
Our looped structure also outperforms the max-cut and random alternatives.
Feature agreement with the teacher, $R^2$, on navval images supports the same trends.

\noindent\textbf{Distillation results.}
We evaluate the frozen student on ImageNet classification and ADE20k segmentation~\cite{imagenet,ade20k}, following~\cite{dinov2,raptor}.
As shown in~\cref{fig:structure} (right), at $K_{\text{enc}}=12$, it achieves 77.1\% accuracy and 39.7 mIoU, compared with the teacher's 79.7\% and 43.1, while reaching a patch-feature $R^2$ of 0.80 on navval images unseen during distillation.
Performance saturates at 12 steps.
We use $K_{\text{enc}}=10$ by default, losing less than one point in ImageNet accuracy and ADE20k mIoU while reducing encoder computation by one sixth.\looseness=-1

\subsection{Benchmarks}
\label{sec:exp_main}

\begin{table}[t]
    \centering
    \captionsetup{skip=4pt}
    \caption{\textbf{NAVSIM-v1} on the test set (\texttt{navtest}).
    Params and GFLOPs are from the cited papers or DrivoR~\cite{drivor}, or measured by us with the official code and input resolution; $^{\dagger}$ marks GFLOPs measured by us.
    GFLOPs per sample count one multiply-add as one FLOP and exclude
    attention matrices~\cite{drivor}. Sub-scores for each training set
    and comparisons with additional methods are provided in
    \cref{sec:supp_navsim_v1}.}
    \label{tab:navsim_v1}

    \begingroup
    \fontsize{6.5pt}{7.6pt}\selectfont
    \renewcommand{\arraystretch}{1.10}
    \setlength{\aboverulesep}{0.35ex}
    \setlength{\belowrulesep}{0.35ex}
    \setlength{\tabcolsep}{0.5pt}

    {\fontsize{7pt}{8.2pt}\selectfont\normalfont
    \raggedright
    (a) Comparison to existing camera-only methods.
    Gray entries are for reference only and excluded from ranking.
    \textbf{Bold} and \underline{underlined} values indicate the best
    and second-best PDMS among the remaining methods, respectively.\par}
    \vspace{2pt}

    \begin{tabularx}{\columnwidth}{l rl|rr|CCCcC|c}
    \toprule
    Method & & & Params & GFLOPs
    & NC & DAC & TTC & Comf. & EP & \textbf{PDMS} \\
    \midrule

    \textcolor{black!40}{PDM-Closed}
    & \cite{pdmclosed}
    & {\tiny\textcolor{black!40}{CoRL'23}}
    & \textcolor{black!40}{--}
    & \textcolor{black!40}{--}
    & \textcolor{black!40}{94.6}
    & \textcolor{black!40}{99.8}
    & \textcolor{black!40}{89.9}
    & \textcolor{black!40}{86.9}
    & \textcolor{black!40}{99.9}
    & \textcolor{black!40}{89.1} \\

    \textcolor{black!40}{Human driver}
    & \cite{navsim}
    & {\tiny\textcolor{black!40}{NeurIPS'24}}
    & \textcolor{black!40}{--}
    & \textcolor{black!40}{--}
    & \textcolor{black!40}{100}
    & \textcolor{black!40}{100}
    & \textcolor{black!40}{100}
    & \textcolor{black!40}{99.9}
    & \textcolor{black!40}{87.5}
    & \textcolor{black!40}{94.8} \\

    \textcolor{black!40}{RAP-DINO$^{*}$}
    & \cite{rap}
    & {\tiny\textcolor{black!40}{ICLR'26}}
    & \textcolor{black!40}{888M}
    & \textcolor{black!40}{4760}
    & \textcolor{black!40}{99.1}
    & \textcolor{black!40}{98.9}
    & \textcolor{black!40}{96.7}
    & \textcolor{black!40}{100}
    & \textcolor{black!40}{90.3}
    & \textcolor{black!40}{93.8} \\

    \midrule
    UniAD & \cite{uniad} & {\tiny CVPR'23}
    & 112M & 8193$^{\dagger}$ & 97.8 & 91.9 & 92.9 & 100 & 78.8 & 83.4 \\

    LTF & \cite{transfuser} & {\tiny TPAMI'23}
    & 56M & 27$^{\dagger}$ & 97.4 & 92.8 & 92.4 & 100 & 79.0 & 83.8 \\

    MeanFuser & \cite{meanfuser} & {\tiny CVPR'26}
    & 55M & 27$^{\dagger}$ & 98.6 & 97.0 & 95.0 & 100 & 82.8 & 89.0 \\

    ReCogDrive & \cite{recogdrive} & {\tiny ICLR'26}
    & 2.1B & 7168$^{\dagger}$ & 97.9 & 97.3 & 94.9 & 100 & 87.3 & 90.8 \\

    Hydra-MDP++ & \cite{hydramdppp} & {\tiny arXiv'25}
    & 83M & 202$^{\dagger}$ & 98.6 & 98.6 & 95.1 & 100 & 85.7 & 91.0 \\

    iPad & \cite{ipad} & {\tiny RA-L'26}
    & 29M & 107$^{\dagger}$ & 98.6 & 98.3 & 94.9 & 100 & 88.0 & 91.7 \\

    SimWAM & \cite{simwam} & {\tiny arXiv'26}
    & 6.7B & 2425$^{\dagger}$ & 98.5 & 99.1 & 96.1 & 99.8 & 86.5 & 91.9 \\

    SparseDriveV2 & \cite{sparsedrivev2} & {\tiny ECCV'26}
    & 50M & 66$^{\dagger}$ & 98.5 & 98.4 & 95.0 & 99.9 & 88.6 & 92.0 \\

    DriveSuprim & \cite{drivesuprim} & {\tiny AAAI'26}
    & 345M & 374$^{\dagger}$ & 98.6 & 98.6 & 95.5 & 100 & 91.3 & 93.5 \\

    Drive-JEPA & \cite{drivejepa} & {\tiny arXiv'26}
    & 311M & 158$^{\dagger}$ & 99.1 & 98.2 & 96.2 & 99.9 & 91.4
    & \underline{93.7} \\

    \midrule
    DrivoR {\tiny (trainval)} & \cite{drivor} & {\tiny CVPR'26}
    & 41M & 350 & 99.0 & 98.9 & 96.7 & 100 & 90.0
    & \underline{93.7} \\

    \rowcolor{oursrow}LoopDrive {\tiny (trainval)} & & &
    \textbf{21M} & 292 & 98.9 & 98.8 & 96.4 & 100 & 90.8
    & \textbf{93.8} \\
    \bottomrule
    \end{tabularx}

    \par\vspace{2pt}
    {\fontsize{6pt}{7pt}\selectfont\raggedright
    $^{*}$: RAP~\cite{rap} is trained on a dataset that is
    10$\times$ larger than navtrain (the default training set).\par}

    \vspace{5pt}
    {\fontsize{7pt}{8.2pt}\selectfont\normalfont
    \raggedright
    (b) LoopDrive vs.\ DrivoR under each training set (PDMS).\par}
    \vspace{2pt}

    \setlength{\tabcolsep}{2pt}
    \begin{tabularx}{\columnwidth}{l|RR|CCCC}
    \toprule
    Method & Params & GFLOPs & train & trainval
    & \shortstack{+65k\\SimScale}
    & \shortstack{+134k\\SimScale} \\
    \midrule
    DrivoR~\cite{drivor}
    & 41M & 350 & 93.1 & 93.7 & 94.0 & 94.6 \\
    \rowcolor{oursrow}LoopDrive
    & 21M & 292 & 93.0 & 93.8 & 94.2 & 94.4 \\
    \midrule
    $\Delta$
    & \textbf{$-$48\%} & \textbf{$-$16.5\%}
    & $-$0.1 & $+$0.1 & $+$0.2 & $-$0.2 \\
    \bottomrule
    \end{tabularx}

    \endgroup
\end{table}

\noindent\textbf{NAVSIM-v1.}
NAVSIM-v1~\cite{navsim} is built on OpenScene~\cite{openscene}, a redistribution of nuPlan~\cite{nuplan}, and scores planners with metrics inspired by closed-loop simulation.
Its main metric, the PDM score (PDMS), multiplies penalties for at-fault collisions and leaving the drivable area with a weighted average of time-to-collision, ego progress, and comfort.

\cref{tab:navsim_v1}(a) compares LoopDrive with existing camera-only methods.
Among models trained without extra SimScale data, LoopDrive achieves the highest PDMS.
It also uses the fewest parameters among methods above 90.0 PDMS.
We highlight the comparison to DriveSuprim: LoopDrive achieves higher PDMS (93.8 vs.\ 93.5) with over 16$\times$ fewer parameters and 21.9\% fewer GFLOPs.
Tab.~\ref{tab:navsim_v1}(b) compares LoopDrive with DrivoR~\cite{drivor} under each training set.
With 48\% fewer parameters and 16.5\% fewer GFLOPs, LoopDrive remains competitive with DrivoR across all training sets, outperforming it on trainval and with 65k SimScale samples, while trailing by 0.1 PDMS on navtrain and 0.2 with 134k SimScale samples.

\begin{table}[t]
    \centering
    \caption{\textbf{Closed-loop evaluation on HUGSIM~\cite{hugsim}}.
    Zero-shot generalization of LoopDrive trained on NAVSIM-v1 trainval.
    Scores are per-difficulty and average route completion (RC)
    and HD-Score.
    \textbf{Bold} and \underline{underlined} values denote the highest
    and second-highest scores in each column, respectively.}
    \label{tab:hugsim}

    \begingroup
    \fontsize{6.5pt}{7.6pt}\selectfont
    \renewcommand{\arraystretch}{1.10}
    \setlength{\tabcolsep}{1.0pt}
    \setlength{\aboverulesep}{0.35ex}
    \setlength{\belowrulesep}{0.35ex}

    \begin{tabularx}{\columnwidth}{l r|CCCCC|CCCCC}
        \toprule
        & & \multicolumn{5}{c|}{RC}
          & \multicolumn{5}{c}{HD-Score} \\
        Method & & E & M & H & X & Avg.
                 & E & M & H & X & Avg. \\
        \midrule

        VAD {\tiny (R50)}
        & \cite{vad}
        & 51.3 & 31.1 & 25.3 & 26.5 & 31.4
        & 36.3 & \phantom{0}9.5 & \phantom{0}8.0 & 11.5 & 13.4 \\

        LTF {\tiny (R34)}
        & \cite{transfuser}
        & 67.8 & 35.1 & 26.2 & 40.5 & 38.9
        & 58.9 & 18.0 & \phantom{0}9.8 & 25.9 & 23.7 \\

        UniAD {\tiny (R101)}
        & \cite{uniad}
        & 78.4 & \textbf{60.5} & 33.6 & 17.8 & 45.9
        & 64.9 & \textbf{45.8} & \textbf{20.6}
        & \phantom{0}6.6 & 32.7 \\

        DrivoR {\tiny (ViT-S)}
        & \cite{drivor}
        & \underline{80.9} & 50.5 & \underline{33.8}
        & \textbf{47.1} & \underline{49.8}
        & \underline{73.3} & 34.6 & 18.8
        & \textbf{32.5} & \underline{35.7} \\

        \midrule
        \rowcolor{oursrow}LoopDrive {\tiny (looped ViT-S)}
        &
        & \textbf{83.6} & \underline{53.3} & \textbf{35.7}
        & \underline{45.5} & \textbf{51.3}
        & \textbf{76.3} & \underline{38.6} & \underline{19.8}
        & \underline{30.4} & \textbf{37.3} \\

        \bottomrule
    \end{tabularx}

    \par\vspace{2pt}
    {\fontsize{6pt}{7pt}\selectfont
    \hfill\textit{E: Easy, M: Medium, H: Hard, X: Extreme}\par}
    \endgroup
\end{table}

\noindent\textbf{HUGSIM.}
HUGSIM~\cite{hugsim} reconstructs scenes from KITTI-360~\cite{kitti}, nuScenes~\cite{nuscenes}, PandaSet~\cite{pandaset}, and Waymo~\cite{waymo} as photorealistic 3D environments, in which the planner controls the ego vehicle in closed loop and observes the scene through RGB cameras rendered from the ego pose.
We evaluate on the pre-challenge scenarios across four difficulty levels, without any fine-tuning, using the NAVSIM-v1 trainval model from Tab.~\ref{tab:navsim_v1} and the evaluation code released by DrivoR~\cite{drivor}.
We report route completion (RC) and the HUGSIM driving score (HD-Score), which combines RC with the averaged NC, DAC, TTC, and comfort scores.

As shown in Tab.~\ref{tab:hugsim}, LoopDrive achieves the highest average RC and HD-Score among the compared methods, reaching 51.3 and 37.3, respectively.
LoopDrive outperforms DrivoR on Easy, Medium, and Hard scenarios, while trailing behind it on Extreme scenarios.
Overall, it improves average RC by 1.5 and HD-Score by 1.6.

\begin{table*}[t]
    \centering
    \caption{\textbf{NAVSIM-v2} \texttt{navhard-two-stage},
    scored with EPDMS after the official metric fix; larger is better.
    No/Yes indicates training without/with extra data.
    For overall EPDMS, \textbf{bold} and \underline{underlined} values
    denote the best and second-best results within each data group,
    respectively.
    Params and GFLOPs are from the cited papers or DrivoR~\cite{drivor}, or measured by us with the official code and input resolution; $^{\dagger}$ marks GFLOPs measured by us.
    Further methods are in \cref{sec:supp_navsim_v2}.}
    \label{tab:navsim_v2}

    \begingroup
    \small
    \setlength{\tabcolsep}{1.5pt}
    \renewcommand{\arraystretch}{1.12}
    \setlength{\aboverulesep}{0.3ex}
    \setlength{\belowrulesep}{0.3ex}

    \resizebox{\textwidth}{!}{%
    \begin{tabular}{
        @{}c|l rl|rr|ccccccccc|ccccccccc|c
    }
        \toprule
        & & & & & &
        \multicolumn{9}{c|}{Stage 1}
        & \multicolumn{9}{c|}{Stage 2}
        & \\

        \shortstack{Extra\\data}
        & Method & & & Params & GFLOPs
        & NC & DAC & DDC & TLC & EP & TTC & LK & HC & EC
        & NC & DAC & DDC & TLC & EP & TTC & LK & HC & EC
        & \textbf{EPDMS} \\
        \midrule

        & LTF {\tiny (R34)}
        & \cite{transfuser} & {\scriptsize TPAMI'23}
        & 56M & 27$^{\dagger}$
        & 96.2 & 79.5 & 99.1 & 99.5 & 84.1 & 95.1 & 94.2 & 97.5 & 79.1
        & 77.7 & 70.2 & 84.2 & 98.0 & 85.1 & 75.6 & 45.4 & 95.7 & 75.9
        & 25.1 \\

        & GTRS-D {\tiny (V2-99)}
        & \cite{gtrs} & {\scriptsize arXiv'25}
        & 81M & 404
        & 98.9 & 96.2 & 99.4 & 99.3 & 72.9 & 98.9 & 95.1 & 96.9 & 39.1
        & 91.2 & 89.4 & 94.4 & 98.8 & 69.5 & 90.0 & 54.3 & 94.0 & 48.7
        & 45.0 \\

        & GTRS-A {\tiny (V2-99)}
        & \cite{gtrs} & {\scriptsize arXiv'25}
        & 171M & 439
        & 98.9 & 95.1 & 99.1 & 99.6 & 76.2 & 99.1 & 94.9 & 97.6 & 54.2
        & 88.1 & 88.8 & 89.3 & 98.9 & 98.9 & 85.9 & 53.7 & 96.8 & 56.9
        & 45.4 \\

        & ZTRS {\tiny (V2-99)}
        & \cite{ztrs} & {\scriptsize ECCV'26}
        & 81M & 840
        & 98.9 & 97.6 & 100 & 100 & 66.7 & 98.9 & 96.2 & 96.7 & 44.0
        & 91.1 & 90.4 & 95.8 & 99.0 & 63.6 & 89.8 & 60.4 & 97.6 & 66.1
        & 48.1 \\

        & DrivoR {\tiny (ViT-S)}
        & \cite{drivor} & {\scriptsize CVPR'26}
        & 41M & 350
        & 98.8 & 95.1 & 98.9 & 100 & 72.6 & 98.7 & 94.0 & 97.6 & 73.3
        & 90.2 & 88.4 & 91.9 & 98.6 & 70.0 & 88.0 & 50.1 & 98.5 & 76.2
        & \underline{48.3} \\

        \rowcolor{oursrow}\cellcolor{white}\multirow{-6}{*}{No}
        & LoopDrive {\tiny (looped ViT-S)}
        & & &
        21M & 292
        & 98.8 & 96.4 & 99.4 & 99.8 & 74.5 & 98.2 & 94.0 & 97.6 & 68.9
        & 88.2 & 89.8 & 92.9 & 99.2 & 73.2 & 86.9 & 51.2 & 97.6 & 68.7
        & \textbf{48.6} \\

        \midrule

        & RAP-DINO {\tiny (10$\times$ data, ViT-H)}
        & \cite{rap} & {\scriptsize ICLR'26}
        & 888M & 4760
        & 97.1 & 94.4 & 98.8 & 99.8 & 83.9 & 96.9 & 94.7 & 96.4 & 66.2
        & 83.2 & 83.9 & 87.4 & 98.0 & 86.9 & 80.4 & 52.3 & 95.2 & 52.4
        & 39.6 \\

        & SimScale {\tiny (+185k SimScale data, V2-99)}
        & \cite{simscale} & {\scriptsize CVPR'26}
        & 81M & 404
        & 99.6 & 99.2 & 99.9 & 100 & 69.6 & 99.6 & 95.8 & 95.6 & 28.4
        & 94.5 & 94.2 & 95.8 & 99.2 & 75.8 & 92.8 & 60.1 & 96.1 & 43.2
        & 53.2 \\

        & DrivoR {\tiny (+65k SimScale data, ViT-S)}
        & \cite{drivor} & {\scriptsize CVPR'26}
        & 41M & 350
        & 98.9 & 97.3 & 99.2 & 99.6 & 77.7 & 99.1 & 95.3 & 97.6 & 68.4
        & 92.3 & 92.2 & 97.0 & 99.0 & 72.1 & 90.3 & 56.3 & 97.1 & 38.8
        & 52.3 \\

        \rowcolor{oursrow}\cellcolor{white}
        & LoopDrive {\tiny (+65k SimScale data, looped ViT-S)}
        & & &
        21M & 292
        & 97.3 & 97.1 & 99.9 & 99.3 & 83.2 & 96.4 & 96.7 & 97.6 & 71.1
        & 92.4 & 88.3 & 94.7 & 99.0 & 79.7 & 89.9 & 57.0 & 95.8 & 38.9
        & 52.8 \\

        & DrivoR {\tiny (+134k SimScale data, ViT-S)}
        & \cite{drivor} & {\scriptsize CVPR'26}
        & 41M & 350
        & 99.1 & 98.2 & 99.3 & 99.8 & 75.4 & 98.7 & 94.9 & 97.6 & 70.2
        & 92.3 & 91.6 & 97.3 & 99.1 & 75.7 & 90.6 & 56.1 & 98.4 & 44.7
        & \textbf{54.6} \\

        \rowcolor{oursrow}\cellcolor{white}\multirow{-6}{*}{Yes}
        & LoopDrive {\tiny (+134k SimScale data, looped ViT-S)}
        & & &
        21M & 292
        & 98.4 & 97.6 & 99.4 & 100 & 80.5 & 98.4 & 96.4 & 97.6 & 71.6
        & 92.1 & 89.1 & 95.9 & 99.0 & 79.2 & 89.6 & 57.4 & 95.7 & 44.2
        & \underline{54.0} \\

        \bottomrule
    \end{tabular}%
    }
    \endgroup
\end{table*}

\noindent\textbf{NAVSIM-v2.}
NAVSIM-v2~\cite{navsimv2} extends NAVSIM-v1 with pseudo-simulation: a second stage evaluates the planner from observations rendered with Gaussian splatting around perturbed ego states, which moves the planner out of its training distribution.
Its metric, the extended PDM score (EPDMS), adds driving-direction, traffic-light, lane-keeping, and extended-comfort terms.
We report the \texttt{navhard-two-stage} split after the official metric fix as in prior work~\cite{drivor}.

The results are presented in Tab.~\ref{tab:navsim_v2}.
Without extra data, LoopDrive achieves the best EPDMS of 48.6 among the compared methods, outperforming DrivoR and ZTRS, which uses a larger V2-99 backbone.
With 65k extra SimScale samples, LoopDrive achieves 52.8 EPDMS, outperforming DrivoR's 52.3.
With 134k samples, it reaches 54.0 EPDMS, surpassing SimScale~\cite{simscale}, which uses 185k extra samples, while remaining slightly below DrivoR's 54.6.

\begin{table}[t]
    \centering
    \caption{\textbf{Model efficiency and quality.}
    Parameter count, forward-pass compute, latency, and peak inference
    memory, measured in fp32 with batch size one on a single PPU.
    $^{\dagger}$: GFLOPs measured by us.
    PDMS is evaluated on NAVSIM-v1 with trainval training.
}
    \label{tab:efficiency}

    \begingroup
    \fontsize{8}{9.6}\selectfont
    \renewcommand{\arraystretch}{1.10}
    \setlength{\tabcolsep}{2pt}
    \setlength{\aboverulesep}{0.35ex}
    \setlength{\belowrulesep}{0.35ex}

    \begin{tabularx}{\columnwidth}{l CcCcC}
        \toprule
        Method & Params & Compute & Latency & Peak Mem & PDMS \\
        & (M)$\downarrow$ & (GFLOPs)$\downarrow$
        & (ms)$\downarrow$ & (MiB)$\downarrow$ & $\uparrow$ \\
        \midrule

        LTF~\cite{transfuser}
        & 56 & 27$^{\dagger}$ & 16.3 & 271 & 83.8 \\

        MeanFuser~\cite{meanfuser}
        & 55 & 27$^{\dagger}$ & 19.9 & 268 & 89.0 \\

        Drive-JEPA~\cite{drivejepa}
        & 311 & 158$^{\dagger}$ & 84.2 & 1229 & 93.7 \\

        DrivoR~\cite{drivor}
        & 41 & 350 & 117.8 & 480 & 93.7 \\

        \midrule
        \rowcolor{oursrow}LoopDrive
        & \textbf{21} & 292 & 112.5 & 403 & \textbf{93.8} \\

        \bottomrule
    \end{tabularx}
    \endgroup
\end{table}

\begin{figure*}[t]
    \centering
    \includegraphics[width=\linewidth]{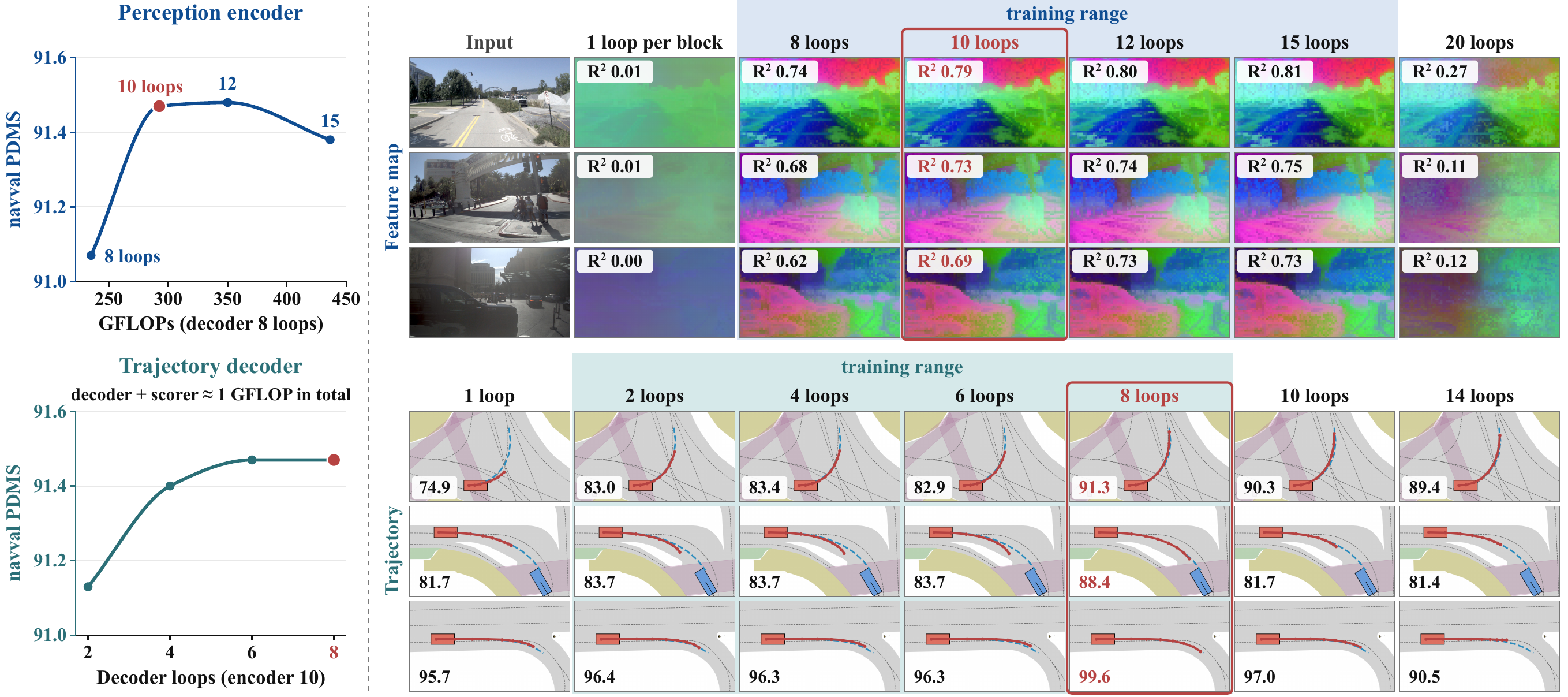}
    \caption{\textbf{Loop count versus accuracy.}
    \emph{Left:} navval PDMS as the number of encoder loops (top, decoder fixed at 8) or decoder loops (bottom, encoder fixed at 10) is varied at test time; the red dot marks the default.
    \emph{Right:} the front-camera feature map of the looped encoder (PCA of the patch tokens, with the $R^2$ to the DINOv2 features) and the trajectory (red) against the human trajectory (blue dashed) for three scenes, with the scene PDMS in the corner.
    ``1 loop per block'' means 5 total encoder loops.\looseness=-1}
    \label{fig:tradeoff}
\end{figure*}

\noindent\textbf{Efficiency.}
Tab.~\ref{tab:efficiency} compares the cost of LoopDrive with representative planners on a single PPU.
Among the planners above 93 PDMS, LoopDrive has the fewest parameters.
Compared with DrivoR, our model halves the parameters, reduces GFLOPs by 16.5\%, lowers peak memory from 480 to 403\,MiB, and runs slightly faster.
Drive-JEPA requires fewer GFLOPs and runs faster, but has 15$\times$ more parameters and 3$\times$ the peak memory of LoopDrive.
Lightweight planners~\cite{transfuser,meanfuser} run faster, but trail by 4.8 to 10.0 PDMS.
Because the loops reuse one set of weights, the number of loops can be changed at inference without retraining, which trades compute for accuracy, as shown in~\cref{fig:tradeoff}.

\subsection{Ablation studies}
\label{sec:exp_ablation}
 
\begin{table}[t]
    \centering
    \captionsetup{skip=4pt}
    \caption{\textbf{Ablations of LoopDrive} on navval (PDMS).
    Looped encoders use 10 block applications; looped trajectory
    decoders and scorers use 8.}
    \label{tab:ablation}

    \begingroup
    \fontsize{8}{9.6}\selectfont
    \renewcommand{\arraystretch}{1.10}
    \setlength{\aboverulesep}{0.35ex}
    \setlength{\belowrulesep}{0.35ex}
    \setlength{\tabcolsep}{2pt}

    {\fontsize{9pt}{9.2pt}\selectfont\normalfont
    \raggedright
    (a) Which stacks to loop\par}
    \vspace{2pt}

    \begin{tabularx}{0.95\columnwidth}{CCC|C|C}
        \toprule
        Encoder & Trajectory & Scorer & Params (M) & PDMS \\
        \midrule
                     & $\checkmark$ &              & 33 & 91.0 \\
        $\checkmark$ &              &              & 29 & 91.0 \\
        \rowcolor{oursrow}$\checkmark$ & $\checkmark$ &              & 21 & \textbf{91.5} \\
        $\checkmark$ & $\checkmark$ & $\checkmark$ & 18 & 90.9 \\
        \bottomrule
    \end{tabularx}

    \par\vspace{5pt}
    {\fontsize{9pt}{9.2pt}\selectfont\normalfont
    \raggedright
    (b) Two-stage training\par}
    \vspace{2pt}

    \begin{tabularx}{0.95\columnwidth}{lCl|C}
        \toprule
        Encoder & Distill. & Stage 2 & PDMS \\
        \midrule
        ViT-S (12 layers) &              & LoRA             & 91.0 \\
        \midrule
        Looped            &              & LoRA             & 87.5 \\
        Looped            & $\checkmark$ & Frozen           & 86.3 \\
        Looped            & $\checkmark$ & Full fine-tuning & 89.5 \\
        \rowcolor{oursrow}Looped            & $\checkmark$ & LoRA             & \textbf{91.5} \\
        \bottomrule
    \end{tabularx}

    \par\vspace{5pt}
    {\fontsize{9pt}{9.2pt}\selectfont\normalfont
    \raggedright
    (c) Variable step count and interval conditioning\par}
    \vspace{2pt}

    \begin{tabularx}{0.95\columnwidth}{CC|C}
        \toprule
        Variable counts & Interval cond. & PDMS \\
        \midrule
        $\checkmark$ &              & 90.3 \\
                     & $\checkmark$ & 91.0 \\
        \rowcolor{oursrow}$\checkmark$ & $\checkmark$ & \textbf{91.5} \\
        \bottomrule
    \end{tabularx}
    \endgroup
\end{table}

All variants in Tab.~\ref{tab:ablation} are trained on navtrain for 20 epochs with the same recipe, without the long-horizon trajectory target, and evaluated by PDMS on navval. Looped stacks run 10 encoder and 8 decoder loops at test time.

\noindent\textbf{Which stacks to loop.}
Tab.~\ref{tab:ablation}(a) compares combinations of looped stacks,
testing the three hypotheses of Sec.~\ref{sec:hypothesis}.
Looping only the trajectory decoder or only the encoder gives the same
PDMS (91.0), and looping both is the best.
We suggest that the looped encoder provides better scene features
and the looped decoder refines the trajectory from them,
so their gains add up.
Our ablation does not support the scoring hypothesis:
looping the scorer as well reduces the parameter count from 21M to 18M,
but lowers PDMS from 91.5 to 90.9.
We suggest that judging a candidate involves several different checks
that independent blocks may specialize in, whereas one shared block
must serve all rounds; we analyze this further in \cref{sec:supp_looped_scorer}.

\noindent\textbf{Two-stage training.}
Tab.~\ref{tab:ablation}(b) tests the two training stages of
Sec.~\ref{sec:arch} against DrivoR's original encoder adapted
with LoRA~\cite{drivor}, which reaches 91.0 PDMS.
Without distillation, the looped encoder takes its shared blocks directly from ViT layers and reaches only 87.5, so repeating pretrained layers and adapting them with LoRA is not enough.
With distillation, it reaches 91.5 and exceeds the 12-layer ViT-S.
For the second stage, a frozen encoder reaches only 86.3 and full fine-tuning 89.5, both clearly below LoRA.
Linear probes on the encoder output explain why (see \cref{sec:supp_structure_probes}): full fine-tuning erodes the distilled patch features, whereas the frozen encoder keeps them but cannot adapt its scene tokens to driving.
LoRA adapts the encoder to driving while keeping the distilled features.

\noindent\textbf{Variable step count and interval conditioning.}
Tab.~\ref{tab:ablation}(c) evaluates the two recurrence designs separately.
Removing interval conditioning lowers PDMS from 91.5 to 90.3, while training with fixed step counts lowers it to 91.0.
Sampling the step count trains the model to produce its final prediction after different numbers of loop iterations.
Interval conditioning provides the shared block with its relative position in the rollout and the interval length $1/K$, allowing its updates to depend on the chosen step count.
The larger drop without conditioning suggests that this explicit information helps the block adapt its updates across different rollout lengths.

\noindent\textbf{Number of loops.}
Fig.~\ref{fig:tradeoff} (left) varies the number of loops at test time.
The encoder saturates quickly.
PDMS rises from 91.1 at 8 loops to 91.5 at 10, and stays at 91.5
and 91.4 for 12 and 15 loops, while every two extra loops
cost another 57.5 GFLOPs, so we use 10 loops.
The feature maps in Fig.~\ref{fig:tradeoff} (top right) are consistent
with this plateau.
Within the training range of 8 to 15 loops, the maps look alike
and their $R^2$ to the DINOv2 features is close across loop counts
(for example, 0.74 to 0.81 in the first row).
Outside the range, the features break down: the maps are nearly uniform
at 5 loops and blurred at 20 loops.
The decoder behaves differently.
The qualitative examples in Fig.~\ref{fig:tradeoff} (bottom right)
show larger deviations from the human trajectory at lower decoder loop counts.
For instance, in the first row the PDMS is 74.9 at a single loop
and 83.0 at 2 loops, against 91.3 at 8 loops.
\section{Conclusion}\label{sec:con}
We study which modules of an end-to-end driving planner benefit from looping.
This study leads to LoopDrive, a compact planner built on DrivoR.
Looping the perception encoder and the trajectory decoder gives a planner with fewer parameters and lower computation that matches or slightly exceeds the original on three benchmarks, while looping the scorer brings no gain, so the benefit of looping depends on the computational role of each module.
Future work could extend selective looping to other driving architectures
and explore its use with temporal inputs and additional sensor modalities.
{
    \small
    \renewcommand{\bibsection}{\vspace*{-23pt}\section*{\refname}}
    \bibliographystyle{ieeenat_fullname}
    \bibliography{main_arxiv}
}

\providecommand{\grayref}[1]{\textcolor{black!40}{#1}}
\raggedbottom
\appendix
\clearpage
\ifdefined\arxivversion
  \newpage
  \twocolumn[\centering\Large\textbf{\thetitle}\\\vspace{0.5em}Appendix\\\vspace{1.0em}]
\else
  \setcounter{page}{1}
  \maketitlesupplementary
\fi
\renewcommand{\dblfloatpagefraction}{0.8}

\section{Description of PDMS and EPDMS Metrics}
\label{sec:supp_metrics}

NAVSIM-v1 uses the Predictive Driver Model Score (PDMS)~\cite{navsim}.
NAVSIM-v2 uses the Extended PDMS (EPDMS)~\cite{navsimv2}.
Both score a trajectory $\tau$ by multiplying a set of penalties $\mathcal{P}$
with a weighted average of the remaining sub-scores $\mathcal{B}$:
\begin{equation}
    s(\tau) =
    \left(\prod_{c \in \mathcal{P}} m_c(\tau)^{w_c}\right)
    \frac{\sum_{c \in \mathcal{B}} w_c\,m_c(\tau)}
         {\sum_{c \in \mathcal{B}} w_c},
    \label{eq:supp_scene_score}
\end{equation}
where $m_c(\tau)$ is the value of sub-score $c$ and $w_c$ is its weight.
\cref{tab:supp_metrics} gives the weights used by NAVSIM to
evaluate the selected trajectory. For multiplicative penalties, the
weight is an exponent. For the remaining terms, it is a coefficient
in the weighted average. A zero weight omits the term.

\begin{table}[t]
    \centering
    \small
    \caption{\textbf{Sub-score weights for PDMS and EPDMS.}}
    \label{tab:supp_metrics}
    \begin{tabular}{lcc}
        \toprule
        Sub-score & PDMS & EPDMS \\
        \midrule
        \multicolumn{3}{l}{\emph{Multiplicative penalties}} \\
        No at-fault collisions (NC)        & 1 & 1 \\
        Drivable area compliance (DAC)     & 1 & 1 \\
        Driving direction compliance (DDC) & 0 & 1 \\
        Traffic light compliance (TLC)     & - & 1 \\
        \midrule
        \multicolumn{3}{l}{\emph{Weighted average}} \\
        Ego progress (EP)                  & 5 & 5 \\
        Time to collision (TTC)            & 5 & 5 \\
        Ego comfort (Comf.)                & 2 & 0 \\
        Lane keeping (LK)                  & - & 2 \\
        History comfort (HC)               & - & 2 \\
        Extended comfort (EC)              & - & 2 \\
        \bottomrule
    \end{tabular}
\end{table}

On NAVSIM-v1, we average the scene scores over the \texttt{navtest} split.
On NAVSIM-v2, we use the \texttt{navhard-\allowbreak two-\allowbreak stage} split after the official metric fix.
For each Stage-1 scene, the benchmark multiplies its score by the
weighted mean score of its Stage-2 continuations.
A continuation receives more weight the closer its starting position is
to the endpoint of the Stage-1 trajectory.
The final EPDMS averages these products over the 450 Stage-1 scenes.
We report both metrics on a scale of 0 to 100.

\section{Training Loss Weights}
\label{sec:supp_loss}

Following DrivoR~\cite{drivor}, we train the planner with
$\mathcal{L}=\mathcal{L}_{\mathrm{traj}}+\mathcal{L}_{\mathrm{score}}$,
where $\mathcal{L}_{\mathrm{traj}}$ supervises the candidate trajectories
and $\mathcal{L}_{\mathrm{score}}$ trains the scorer.
The scorer loss is the sum of six equally weighted binary cross-entropy
losses, one each for NC, DAC, DDC, TTC, EP, and comfort.

\begin{table}[t]
    \centering
    \small
    \caption{\textbf{Inference weights for trajectory selection.}
    LoopDrive and DrivoR use the same weights.}
    \label{tab:supp_selector}
    \begin{tabular}{lrrrrrr}
        \toprule
        Benchmark & NC & DAC & DDC & TTC & EP & Comf. \\
        \midrule
        NAVSIM-v1 &  1 &  1 & 0 &  5 &  5 & 2 \\
        NAVSIM-v2 & 10 & 13 & 6 & 14 & 15 & 2 \\
        \bottomrule
    \end{tabular}
\end{table}

\section{Inference Weights of the Sub-scores}
\label{sec:supp_selector}

At inference, the scorer predicts the sub-scores of each candidate trajectory.
We combine them with \cref{eq:supp_scene_score}, using the weights in
Tab.~\ref{tab:supp_selector}, and select the trajectory with the highest score.
On NAVSIM-v1, the weights equal the PDMS weights in Tab.~\ref{tab:supp_metrics}.
On NAVSIM-v2, we use the weights that DrivoR tuned on the
\texttt{warmup-\allowbreak two-\allowbreak stage} split, without changes.

\section{Implementation Details}
\label{sec:supp_implementation}

\noindent\textbf{Encoder distillation.}
We distill the looped encoder from a frozen DINOv2 ViT-S with registers~\cite{dinov2}
on ImageNet-1k, using random crops at the camera resolution ($672\times1148$) and horizontal flips.
The five student blocks correspond to teacher layers 1, 2--4, 5--8, 9--11, and 12, and are initialized from teacher layers 1, 3, 6, 10, and 12, respectively.
Since learned camera registers exist only after driving training, their 16 slots are filled with random tokens.
Following RAPTOR~\cite{raptor}, distillation has two stages of 10 epochs each.
In the first stage, each block starts from the teacher state at the beginning of its segment and learns that segment alone, with a teacher-forcing weight of 0.5 annealed to zero over the first 2.5 epochs.
In the second stage, the five blocks are connected and trained on their own rollout.
In both stages, the loop counts of the middle blocks are redrawn at every step from the ranges below, and the $k$-th application of a block is matched to the teacher state at the corresponding depth within its segment, interpolated between adjacent layers.
The loss is the relative error to the teacher on every intermediate state and on the final tokens, with an extra term on the 21 non-patch tokens (class, register, and camera-register tokens).
Each stage uses AdamW with weight decay $10^{-4}$, a linear warm-up over 10k steps to a learning rate of $10^{-4}$, cosine decay to $10^{-6}$, and a total batch size of 64 (20k steps per epoch).
We use the final student without checkpoint selection.

\noindent\textbf{Structure screen.}
Each structure in \cref{fig:structure} (left) is distilled for one ImageNet epoch, 10k steps per stage, with the recipe above, except that each block is applied a fixed number of times equal to the number of layers it covers, and each stage warms up over 500 steps.
Each block is initialized from the middle layer of its segment (the lower one for even lengths).
\emph{Max-cut} keeps layers 1 and 12 outside the loops and splits layers 2--11 into three segments of at least two layers that maximize the block score of RAPTOR~\cite{raptor} on the teacher's layer-to-layer cosine similarity, computed on 1,000 ImageNet validation images; this gives 2--3, 4--9, and 10--11.
\emph{Random cut} also keeps layers 1 and 12 outside and splits layers 2--11 at random boundaries into 2--3, 4--5, and 6--11.
\emph{RAPTOR cut} applies the three-block split that RAPTOR reports for ViT-B (1--7, 8--10, 11--12) to ViT-S.
For the linear probe, we concatenate the final class token with the mean patch token, select the learning rate on 10\% of the 100 training images per class, retrain on all of them, and average the top-1 accuracy over three probe seeds.
$R^2$ is computed on the final patch tokens of a subset of navval scenes, so it is not directly comparable with the $R^2$ in \cref{fig:structure} (right), which is computed on all navval scenes.

\noindent\textbf{Driving model.}
We use four camera images at $672 \times 1148$ pixels and 16 camera registers per view. 
We freeze the distilled encoder, including its step conditioning, and adapt it with rank-32 LoRA on the query and value projections of the attention layers and on the MLP layers.
We train the looped trajectory decoder and the four untied scorer blocks from scratch.
As in DrivoR, the untied decoder of \cref{tab:ablation}(a) has one trajectory head after its input and one after each of its four blocks; the looped decoder decodes only its final state with a single head.
Looping the decoder therefore saves about 3M parameters in the blocks and 5M in the heads, whereas looping the scorer shares its four blocks but keeps its score heads, which saves 3M.

\noindent\textbf{Loop counts.}
The first and last encoder blocks are applied once ($K_1=K_5=1$).
During training, the loop counts of the three middle blocks are sampled uniformly from $K_2\in[2,4]$, $K_3\in[2,5]$, and $K_4\in[2,4]$, and the decoder count is sampled from $K_{\text{traj}}\in[2,8]$ following $\mathrm{Beta}(2,1)$.
At inference, we use $(K_2,K_3,K_4)=(2,4,2)$, \ie, $K_{\text{enc}}=10$ block applications, and $K_{\text{traj}}=8$ by default.

\noindent\textbf{Training.}
Our default driving recipe uses AdamW with a learning rate of
$2\times10^{-4}$, 10\% linear warm-up, cosine decay, and a total batch size of 64. 
We train for 20 epochs by default. 
For the NAVSIM-v1 benchmark, we use 25 epochs and the additional long-horizon trajectory target, consistent with DrivoR~\cite{drivor}. 
The \texttt{navval} ablations use 20 epochs without this target.
With SimScale data, we use a total batch size of 128, scale the learning rate by $\sqrt{2}$ to $2.83\times10^{-4}$, and train for 30 epochs on NAVSIM-v1 and 60 epochs on NAVSIM-v2.

\section{Why Use LoRA After Distillation?}
\label{sec:supp_structure_probes}

\cref{tab:ablation}(b) trains the same distilled encoder on driving data in three ways: frozen (86.3 PDMS), fully fine-tuned (89.5), or adapted with LoRA (91.5).
To see why, we apply linear probes \emph{after driving training}: on the patch tokens for vehicles and drivable area, and on the scene tokens for the future ego trajectory.
We also measure the patch $R^2$ to the DINOv2 teacher.

\begin{figure*}[p]
    \centering
    \includegraphics[width=\textwidth]{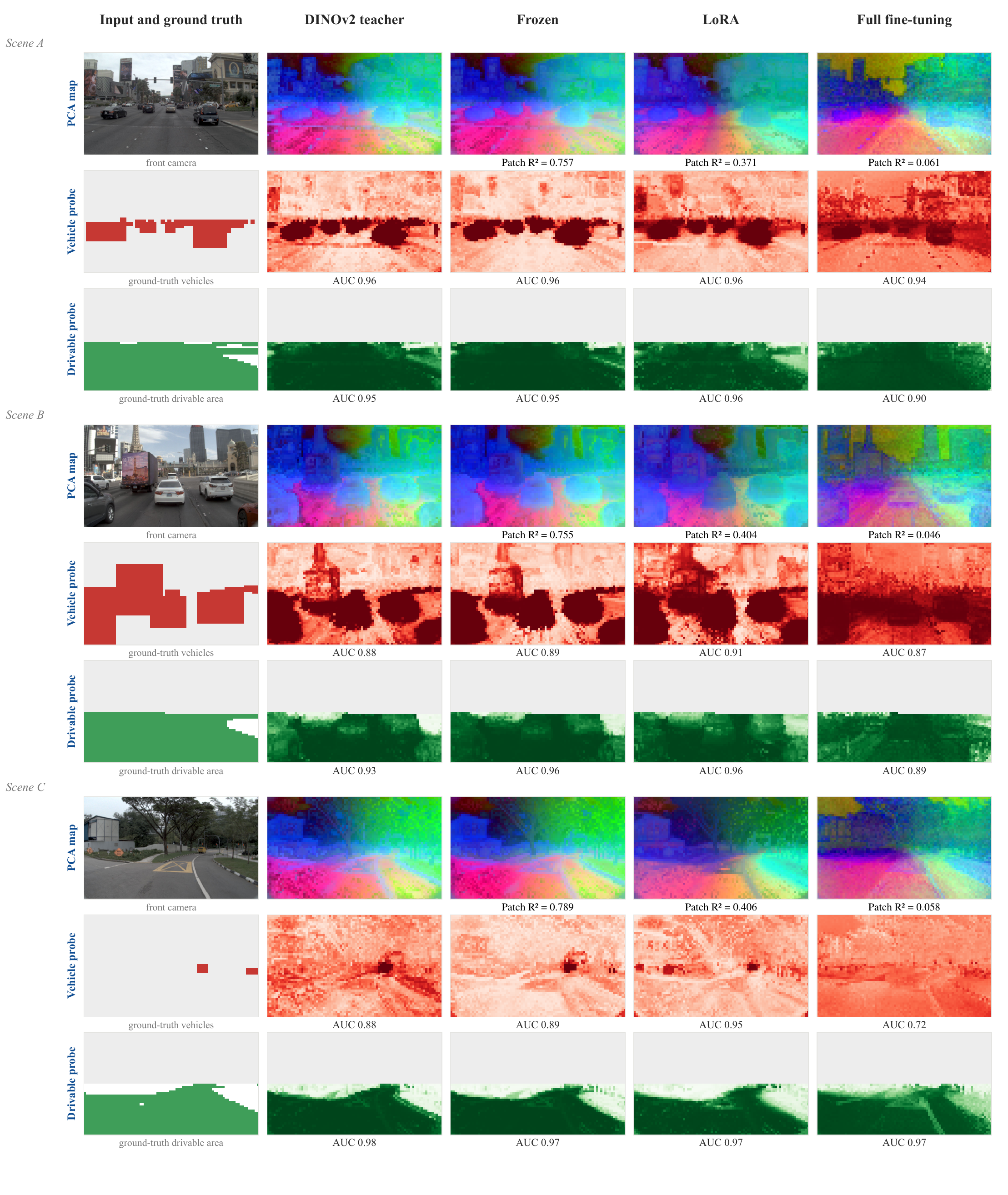}
    \caption{\textbf{Patch features after driving training.}
    Top: PCA of the final front-camera patch tokens, with patch $R^2$ to the DINOv2 teacher.
    Middle and bottom: vehicle and drivable-area probe maps (ground truth on the left, AUC below).}
    \label{fig:supp_representation_probes}
\end{figure*}

The frozen encoder keeps the vehicle information (0.79 AP, Tab.~\ref{tab:supp_representation_probes}), but its scene tokens add no trajectory information: ADE is 2.50\,m, compared with 2.38\,m from ego velocity and driving command alone.
Full fine-tuning makes the scene tokens useful (2.14\,m) but drops vehicle AP to 0.67; in all three scenes of \cref{fig:supp_representation_probes}, its vehicle probe map has the lowest AUC.
LoRA keeps both (0.79 AP, 2.12\,m).
Its patch $R^2$ (0.37--0.41) lies between the frozen encoder (0.76--0.79) and full fine-tuning (0.05--0.06), as shown in \cref{fig:supp_representation_probes}. LoRA moves the features only partway, enough to add driving information without overwriting the distilled vehicle information.
\cref{fig:teaser}(c) and \cref{fig:tradeoff} show the encoder \emph{before driving training}, so their $R^2$ matches the frozen encoder.

\begin{table}[t]
    \centering
    \small
    \setlength{\tabcolsep}{4pt}
    \caption{\textbf{Linear probes after driving training.}
    We report vehicle average precision (AP), drivable-area AUC,
    and trajectory average displacement error (ADE, in meters).
    The first row uses only ego velocity and driving command.}
    \label{tab:supp_representation_probes}
    \begin{tabular}{lccc}
        \toprule
        & \multicolumn{2}{c}{Patch tokens} & Scene tokens \\
        \cmidrule(lr){2-3}
        Setting & Vehicle & Drivable area & Trajectory \\
                & AP$\uparrow$ & AUC$\uparrow$ & ADE$\downarrow$ \\
        \midrule
        Ego inputs only  & --   & --   & 2.38 \\
        Frozen           & 0.79 & 0.93 & 2.50 \\
        Full fine-tuning & 0.67 & 0.92 & 2.14 \\
        \rowcolor{oursrow}LoRA (ours)      & 0.79 & 0.94 & 2.12 \\
        \bottomrule
    \end{tabular}
\end{table}

\section{Why Does the Looped Scorer Lower PDMS?}
\label{sec:supp_looped_scorer}

Replacing the four untied scorer blocks with one block looped for 8 steps lowers PDMS from 91.5 to 90.9 (\cref{tab:ablation}(a)).
We attribute this to the several different checks involved in scoring a candidate: independent blocks may specialize in them, whereas a looped scorer must handle all of them with one shared block.
We examine this explanation in three steps (\cref{tab:supp_scorer}).

\noindent\textbf{The gap comes from the scorer.}
To separate the scorer from the trajectory decoder, we let both scorers rate the same 64 candidates per scene, all generated by LoopDrive, and select a trajectory with the same rule.
The looped scorer still scores lower (90.8 vs.\ 91.5), so the gap comes from its predictions.

\noindent\textbf{The checks are not affected equally.}
Both scorers rank candidates by EP equally well, but the looped scorer is slightly worse on all four safety checks.
Because the selection score multiplies the safety sub-scores (\cref{eq:supp_scene_score}), a small error on one check can make the planner select a trajectory that scores zero.
This happens in 96 more scenes with the looped scorer (618 vs.\ 522).

\noindent\textbf{The gap appears only in unseen scenes.}
On training scenes, both scorers reach the same PDMS, and the looped scorer predicts NC, DAC, and DDC as well as the untied scorer.
The shared block therefore has enough capacity to fit all checks; what it lacks is separate weights for each round.
With independent blocks, each round can specialize, and this specialization pays off as better generalization of the safety checks to unseen scenes rather than as a better fit to the training scenes.
LoopDrive therefore keeps the untied scorer.

\begin{table}[t]
    \centering
    \footnotesize
    \setlength{\tabcolsep}{3pt}
    \caption{\textbf{Scorer predictions on a shared candidate pool.}
    Looped: one block applied 8 times; untied: 4 independent blocks.
    Both rate the same 64 LoopDrive candidates per scene.
    Zero: scenes whose selected trajectory scores zero.
    NC--TTC: within-scene AUROC; EP: within-scene Spearman correlation (both $\times100$).
    Comfort is omitted: 99.9\% of candidates are comfortable.}
    \label{tab:supp_scorer}
    \begin{tabular*}{\columnwidth}{@{\extracolsep{\fill}}lcc|ccccc@{}}
        \toprule
        Scorer & PDMS & Zero & NC & DAC & DDC & TTC & EP \\
        \midrule
        \multicolumn{8}{@{}l}{\textit{navtrain (training scenes)}} \\
        Looped & 94.9 & 29 & 97.3 & 97.3 & 95.3 & 94.6 & 67.3 \\
        Untied & 94.8 & 31 & 97.1 & 97.3 & 94.9 & 95.3 & 66.3 \\
        \midrule
        \multicolumn{8}{@{}l}{\textit{navval (unseen scenes)}} \\
        Looped & 90.8 & 618 & 94.1 & 94.9 & 92.0 & 90.5 & 61.2 \\
        Untied & 91.5 & 522 & 94.6 & 95.1 & 92.7 & 91.1 & 61.2 \\
        \bottomrule
    \end{tabular*}
\end{table}

\definecolor{oursrow}{RGB}{226,232,250}
\newsavebox{\supptabL}\newsavebox{\supptabR}
\begin{table*}[t]
    \centering
    \caption{\textbf{NAVSIM-v1 on \texttt{navtest}}, extending \cref{tab:navsim_v1}(a).
    C: camera; L: LiDAR.
    Gray entries are shown for reference; LoopDrive is highlighted.
    Params and GFLOPs are from the cited papers or DrivoR~\cite{drivor}, or measured by us with the official code and input resolution; $^{\dagger}$ marks GFLOPs measured by us; one multiply-add counts as one FLOP and attention matrices are excluded; -- denotes not reported.
    $^{\ddagger}$The amount of SimScale data used is not specified in~\cite{teaware} or its released code.}
    \label{tab:supp_navsim_v1}
    \small
    \setlength{\tabcolsep}{1.8pt}
    \sbox{\supptabL}{%
        \begin{tabular}{@{}l@{\hspace{2pt}}r@{\hspace{2pt}}l|c|rr|ccccc|c@{}}
        \toprule
        Method & & & Mod. & Params & GFLOPs & NC & DAC & TTC & Comf. & EP & PDMS \\
        \midrule
        \multicolumn{12}{@{}l}{\emph{Reference.}} \\
        \grayref{PDM-Closed} & \cite{pdmclosed} & \grayref{{\tiny CoRL'23}} & \grayref{--} & \grayref{--} & \grayref{--} & \grayref{94.6} & \grayref{99.8} & \grayref{89.9} & \grayref{86.9} & \grayref{99.9} & \grayref{89.1} \\
        \grayref{Human driver} & \cite{navsim} & \grayref{{\tiny NeurIPS'24}} & \grayref{--} & \grayref{--} & \grayref{--} & \grayref{100} & \grayref{100} & \grayref{100} & \grayref{99.9} & \grayref{87.5} & \grayref{94.8} \\
        \midrule
        \multicolumn{12}{@{}l}{\emph{Test-time training or search.}} \\
        \grayref{Centaur} & \cite{centaur} & \grayref{{\tiny arXiv'25}} & \grayref{C} & \grayref{--} & \grayref{--} & \grayref{99.5} & \grayref{98.9} & \grayref{98.0} & \grayref{100} & \grayref{85.9} & \grayref{92.6} \\
        \grayref{HAD} & \cite{had} & \grayref{{\tiny ECCV'26}} & \grayref{C+L} & \grayref{--} & \grayref{--} & \grayref{98.2} & \grayref{97.3} & \grayref{97.5} & \grayref{100} & \grayref{87.4} & \grayref{90.2} \\
        \grayref{DriveSafer} & \cite{drivesafer} & \grayref{{\tiny arXiv'26}} & \grayref{C+L} & \grayref{--} & \grayref{--} & \grayref{98.3} & \grayref{98.7} & \grayref{94.6} & \grayref{100} & \grayref{84.4} & \grayref{90.3} \\
        \grayref{ReflectDrive-2} & \cite{reflectdrive2} & \grayref{{\tiny arXiv'26}} & \grayref{C} & \grayref{--} & \grayref{--} & \grayref{97.3} & \grayref{98.1} & \grayref{92.5} & \grayref{100} & \grayref{89.4} & \grayref{91.0} \\
        \grayref{TOAD {\tiny (on DrivoR, +134k SimScale)}} & \cite{toad} & \grayref{{\tiny arXiv'26}} & \grayref{C} & \grayref{--} & \grayref{--} & \grayref{99.0} & \grayref{99.3} & \grayref{96.8} & \grayref{100} & \grayref{91.8} & \grayref{94.7} \\
        \grayref{EvaDrive} & \cite{evadrive} & \grayref{{\tiny arXiv'25}} & \grayref{C} & \grayref{--} & \grayref{--} & \grayref{98.9} & \grayref{98.5} & \grayref{96.2} & \grayref{100} & \grayref{93.9} & \grayref{94.9} \\
        \midrule
        \multicolumn{12}{@{}l}{\emph{Best-of-N scores.}} \\
        \grayref{AutoVLA} & \cite{autovla} & \grayref{{\tiny NeurIPS'25}} & \grayref{C} & \grayref{--} & \grayref{--} & \grayref{99.1} & \grayref{97.1} & \grayref{97.1} & \grayref{100} & \grayref{87.6} & \grayref{92.1} \\
        \grayref{DriveVLA-W0} & \cite{drivevlaw0} & \grayref{{\tiny ICLR'26}} & \grayref{C} & \grayref{--} & \grayref{--} & \grayref{99.3} & \grayref{97.4} & \grayref{97.0} & \grayref{99.9} & \grayref{88.3} & \grayref{93.0} \\
        \midrule
        \multicolumn{12}{@{}l}{\emph{Ensemble methods.}} \\
        \grayref{Hydra-MDP-C {\tiny (V2-99)}} & \cite{hydramdp} & \grayref{{\tiny arXiv'24}} & \grayref{C+L} & \grayref{--} & \grayref{--} & \grayref{98.7} & \grayref{98.2} & \grayref{95.0} & \grayref{100} & \grayref{86.5} & \grayref{91.0} \\
        \grayref{R2SE} & \cite{r2se} & \grayref{{\tiny TPAMI'26}} & \grayref{C} & \grayref{--} & \grayref{--} & \grayref{99.0} & \grayref{97.9} & \grayref{96.4} & \grayref{100} & \grayref{86.8} & \grayref{91.6} \\
        \midrule
        \multicolumn{12}{@{}l}{\emph{Methods using 10$\times$ more training data.}} \\
        \grayref{RAP-DINO} & \cite{rap} & \grayref{{\tiny ICLR'26}} & \grayref{C} & \grayref{888M} & \grayref{4760} & \grayref{99.1} & \grayref{98.9} & \grayref{96.7} & \grayref{100} & \grayref{90.3} & \grayref{93.8} \\
        \midrule
        \multicolumn{12}{@{}l}{\emph{Multi-modal methods.}} \\
        TransFuser & \cite{transfuser} & {\tiny TPAMI'23} & C+L & -- & -- & 97.7 & 92.8 & 92.8 & 100 & 79.2 & 84.0 \\
        DiffusionDrive & \cite{diffusiondrive} & {\tiny CVPR'25} & C+L & -- & -- & 98.2 & 96.2 & 94.7 & 100 & 82.2 & 88.1 \\
        Hydra-MDP {\tiny (V2-99)} & \cite{hydramdp} & {\tiny arXiv'24} & C+L & -- & -- & 98.4 & 97.8 & 93.9 & 100 & 86.5 & 90.3 \\
        FutureX & \cite{futurex} & {\tiny arXiv'25} & C+L & -- & -- & 99.6 & 97.2 & 96.7 & 99.8 & 84.8 & 90.6 \\
        DiffusionDriveV2 & \cite{diffusiondrivev2} & {\tiny arXiv'25} & C+L & -- & -- & 98.3 & 97.9 & 94.8 & 99.9 & 87.5 & 91.2 \\
        \midrule
        \multicolumn{12}{@{}l}{\emph{Camera-only methods.}} \\
        Ego-status MLP & \cite{navsim} & {\tiny NeurIPS'24} & C & -- & -- & 93.0 & 77.3 & 83.6 & 100 & 62.8 & 65.6 \\
        UniVLA & \cite{univla} & {\tiny ICLR'26} & C & -- & -- & 96.9 & 91.1 & 91.7 & 96.7 & 76.8 & 81.7 \\
        DrivingGPT & \cite{drivinggpt} & {\tiny ICCV'25} & C & -- & -- & 98.9 & 90.7 & 94.9 & 95.6 & 79.7 & 82.4 \\
        UniAD & \cite{uniad} & {\tiny CVPR'23} & C & 112M & 8193$^{\dagger}$ & 97.8 & 91.9 & 92.9 & 100 & 78.8 & 83.4 \\
        LTF & \cite{transfuser} & {\tiny TPAMI'23} & C & 56M & 27$^{\dagger}$ & 97.4 & 92.8 & 92.4 & 100 & 79.0 & 83.8 \\
        PARA-Drive & \cite{paradrive} & {\tiny CVPR'24} & C & -- & -- & 97.9 & 92.4 & 93.0 & 99.8 & 79.3 & 84.0 \\
        DriveX-S & \cite{drivex} & {\tiny ICCV'25} & C & -- & -- & 97.5 & 94.0 & 93.0 & 100 & 79.7 & 84.5 \\
        LAW & \cite{law} & {\tiny ICLR'25} & C & -- & -- & 96.4 & 95.4 & 88.7 & 99.9 & 81.7 & 84.6 \\
        World4Drive & \cite{world4drive} & {\tiny ICCV'25} & C & -- & -- & 97.4 & 94.3 & 92.8 & 100 & 79.9 & 85.1 \\
        LFG & \cite{lfg} & {\tiny CVPR'26} & C & 1.45B & -- & 98.2 & 93.7 & 94.4 & 100 & 79.1 & 85.2 \\
        DRAMA & \cite{drama} & {\tiny arXiv'24} & C & -- & -- & 98.0 & 93.1 & 94.8 & 100 & 80.1 & 85.5 \\
        NoRD & \cite{nord} & {\tiny CVPR'26} & C & 3B & -- & 97.6 & 94.9 & 93.5 & 100 & 79.3 & 85.6 \\
        VADv2 & \cite{vadv2} & {\tiny ICLR'26} & C & -- & -- & 98.1 & 94.8 & 94.3 & 100 & 80.6 & 86.2 \\
        PRIX & \cite{prix} & {\tiny RA-L'26} & C & -- & -- & 98.1 & 96.3 & 94.1 & 100 & 82.3 & 87.8 \\
        DIVER & \cite{diver} & {\tiny TPAMI'26} & C & -- & -- & 98.5 & 96.5 & 94.9 & 100 & 82.6 & 88.3 \\
        MeanFuser & \cite{meanfuser} & {\tiny CVPR'26} & C & 55M & 27$^{\dagger}$ & 98.6 & 97.0 & 95.0 & 100 & 82.8 & 89.0 \\
        \bottomrule
        \end{tabular}
    }%
    \sbox{\supptabR}{%
        \begin{tabular}{@{}l@{\hspace{2pt}}r@{\hspace{2pt}}l|c|rr|ccccc|c@{}}
        \toprule
        Method & & & Mod. & Params & GFLOPs & NC & DAC & TTC & Comf. & EP & PDMS \\
        \midrule
        \multicolumn{12}{@{}l}{\emph{Camera-only methods (continued).}} \\
        AutoVLA & \cite{autovla} & {\tiny NeurIPS'25} & C & -- & -- & 98.4 & 95.6 & 98.0 & 99.9 & 81.9 & 89.1 \\
        DriveLaW & \cite{drivelaw} & {\tiny CVPR'26} & C & -- & -- & 99.0 & 97.1 & 96.7 & 100 & 81.3 & 89.1 \\
        ForeDrive & \cite{foredrive} & {\tiny arXiv'26} & C & 118M & -- & 98.6 & 97.6 & 95.6 & 100 & 83.8 & 89.9 \\
        RAF-VLA & \cite{rafvla} & {\tiny arXiv'26} & C & -- & -- & 98.0 & 98.5 & 93.9 & 99.7 & 85.2 & 90.0 \\
        FeasibleFlow & \cite{feasibleflow} & {\tiny arXiv'26} & C & -- & -- & 97.9 & 98.6 & 93.8 & 99.8 & 85.4 & 90.1 \\
        DriveVLA-W0 & \cite{drivevlaw0} & {\tiny ICLR'26} & C & -- & -- & 98.7 & 99.1 & 95.3 & 99.3 & 83.3 & 90.2 \\
        AdaThinkDrive & \cite{adathinkdrive} & {\tiny ICRA'26} & C & -- & -- & 98.4 & 97.8 & 95.2 & 100 & 84.4 & 90.3 \\
        ExploreVLA & \cite{sheng2026explorevla} & {\tiny ECCV'26} & C & -- & -- & 98.8 & 98.4 & 96.5 & 99.9 & 83.5 & 90.4 \\
        ReCogDrive & \cite{recogdrive} & {\tiny ICLR'26} & C & 2.1B & 7168$^{\dagger}$ & 97.9 & 97.3 & 94.9 & 100 & 87.3 & 90.8 \\
        SUV & \cite{suv} & {\tiny arXiv'26} & C & 6B & -- & 99.1 & 97.8 & 96.7 & 100 & 84.6 & 90.8 \\
        Hydra-MDP++ & \cite{hydramdppp} & {\tiny arXiv'25} & C & 83M & 202$^{\dagger}$ & 98.6 & 98.6 & 95.1 & 100 & 85.7 & 91.0 \\
        SGDrive & \cite{sgdrive} & {\tiny CVPR'26} & C & 2B & -- & 98.6 & 97.8 & 96.2 & 100 & 85.8 & 91.1 \\
        LaST-VLA & \cite{lastvla} & {\tiny NeurIPS'26} & C & 8B & -- & 98.7 & 97.9 & 95.6 & 100 & 86.8 & 91.3 \\
        iPad & \cite{ipad} & {\tiny RA-L'26} & C & 29M & 107$^{\dagger}$ & 98.6 & 98.3 & 94.9 & 100 & 88.0 & 91.7 \\
        DriveFine & \cite{drivefine} & {\tiny ECCV'26} & C & 8B & -- & 98.8 & 98.6 & 96.2 & 100 & 86.9 & 91.8 \\
        WA-JEPA & \cite{wajepa} & {\tiny arXiv'26} & C & -- & -- & 99.5 & 98.3 & 97.7 & 100 & 85.0 & 91.8 \\
        SimWAM & \cite{simwam} & {\tiny arXiv'26} & C & 6.7B & 2425$^{\dagger}$ & 98.5 & 99.1 & 96.1 & 99.8 & 86.5 & 91.9 \\
        SparseDriveV2 & \cite{sparsedrivev2} & {\tiny ECCV'26} & C & 50M & 66$^{\dagger}$ & 98.5 & 98.4 & 95.0 & 99.9 & 88.6 & 92.0 \\
        LDiP-VLA & \cite{ldip} & {\tiny NeurIPS'26} & C & 2B & -- & 99.0 & 98.1 & 98.6 & 98.2 & 88.8 & 92.1 \\
        DriveSuprim & \cite{drivesuprim} & {\tiny AAAI'26} & C & 345M & 374$^{\dagger}$ & 98.6 & 98.6 & 95.5 & 100 & 91.3 & 93.5 \\
        Drive-JEPA & \cite{drivejepa} & {\tiny arXiv'26} & C & 311M & 158$^{\dagger}$ & 99.1 & 98.2 & 96.2 & 99.9 & 91.4 & 93.7 \\
        DriftingPlanner & \cite{driftingplanner} & {\tiny arXiv'26} & C & -- & -- & 98.8 & 98.9 & 96.2 & 100 & 90.7 & 93.8 \\
        PlanWAM & \cite{planwam} & {\tiny arXiv'26} & C & -- & -- & 98.9 & 98.8 & 96.3 & 100 & 91.0 & 93.8 \\
        TEA {\tiny (on DrivoR)} & \cite{teaware} & {\tiny ECCV'26} & C & -- & -- & 99.0 & 98.7 & 96.9 & 100 & 90.8 & 94.4 \\
        CLOVER & \cite{clover} & {\tiny arXiv'26} & C & -- & -- & 99.1 & 99.0 & 96.9 & 100 & 91.7 & 94.5 \\
        ConDenseDrive & \cite{condensedrive} & {\tiny arXiv'26} & C & -- & -- & 99.3 & 98.8 & 96.8 & 100 & 91.9 & 94.5 \\
        DriveZero & \cite{drivezero} & {\tiny arXiv'26} & C & 338M & -- & 99.0 & 99.2 & 96.0 & 100 & 93.1 & 94.8 \\
        TerraTransfer++ & \cite{terratransfer} & {\tiny arXiv'26} & C & -- & -- & 98.9 & 99.5 & 92.2 & 99.9 & 96.9 & 95.5 \\
        \midrule
        \multicolumn{12}{@{}l}{\emph{Camera-only methods with extra SimScale data.}} \\
        TEA {\tiny (on DrivoR, +SimScale$^{\ddagger}$)} & \cite{teaware} & {\tiny ECCV'26} & C & -- & -- & 99.7 & 99.7 & 98.1 & 100 & 92.2 & 95.1 \\
        DriveZero-Scale {\tiny (+237k SimScale)} & \cite{drivezero} & {\tiny arXiv'26} & C & 338M & -- & 99.2 & 99.4 & 97.3 & 99.9 & 92.5 & 95.3 \\
        \midrule
        \multicolumn{12}{@{}l}{\emph{DrivoR and LoopDrive under each training set.}} \\
        DrivoR {\tiny (navtrain)} & \cite{drivor} & {\tiny CVPR'26} & C & 41M & 350 & 98.9 & 98.3 & 96.2 & 100 & 89.1 & 93.1 \\
        DrivoR {\tiny (trainval)} & \cite{drivor} & {\tiny CVPR'26} & C & 41M & 350 & 99.0 & 98.9 & 96.7 & 100 & 90.0 & 93.7 \\
        DrivoR {\tiny (+65k SimScale)} & \cite{drivor} & {\tiny CVPR'26} & C & 41M & 350 & 99.1 & 99.0 & 96.9 & 100 & 90.3 & 94.0 \\
        DrivoR {\tiny (+134k SimScale)} & \cite{drivor} & {\tiny CVPR'26} & C & 41M & 350 & 99.1 & 99.2 & 96.9 & 100 & 91.6 & 94.6 \\
        \rowcolor{oursrow} \textbf{LoopDrive} {\tiny (navtrain)} &  &  & C & 21M & 292 & 98.8 & 98.7 & 96.0 & 100 & 89.6 & 93.0 \\
        \rowcolor{oursrow} \textbf{LoopDrive} {\tiny (trainval)} &  &  & C & 21M & 292 & 98.9 & 98.8 & 96.4 & 100 & 90.8 & 93.8 \\
        \rowcolor{oursrow} \textbf{LoopDrive} {\tiny (+65k SimScale)} &  &  & C & 21M & 292 & 99.0 & 99.1 & 96.6 & 100 & 91.2 & 94.2 \\
        \rowcolor{oursrow} \textbf{LoopDrive} {\tiny (+134k SimScale)} &  &  & C & 21M & 292 & 99.0 & 99.1 & 96.7 & 100 & 91.5 & 94.4 \\
        \bottomrule
        \end{tabular}
    }%
    \setlength{\dimen0}{\wd\supptabL}%
    \ifdim\wd\supptabR>\dimen0 \setlength{\dimen0}{\wd\supptabR}\fi
    \resizebox{\dimexpr 0.495\textwidth*\wd\supptabL/\dimen0\relax}{!}{\raisebox{-\height}{\usebox{\supptabL}}}\hfill
    \resizebox{\dimexpr 0.495\textwidth*\wd\supptabR/\dimen0\relax}{!}{\raisebox{-\height}{\usebox{\supptabR}}}
\end{table*}
\begin{table*}[t]
    \centering
    \caption{\textbf{NAVSIM-v2} \texttt{navhard-two-stage}, scored with EPDMS after the official metric fix; extending \cref{tab:navsim_v2}.
    Rows of methods whose own papers predate the fix (GTRS, ZTRS, SimScale) use the re-evaluated values reported by DrivoR~\cite{drivor}.
    Gray entries are shown for reference; LoopDrive is highlighted.
    Params and GFLOPs are from the cited papers or DrivoR~\cite{drivor}, or measured by us with the official code and input resolution; $^{\dagger}$ marks GFLOPs measured by us; one multiply-add counts as one FLOP and attention matrices are excluded; -- denotes not reported.
    $^{\ddagger}$The amount of SimScale data used is not specified in~\cite{teaware} or its released code.}
    \label{tab:supp_navsim_v2}
    \small
    \setlength{\tabcolsep}{1.8pt}
    \resizebox{\textwidth}{!}{%
    \begin{tabular}{@{}l@{\hspace{2pt}}r@{\hspace{2pt}}l|rr|ccccccccc|ccccccccc|c@{}}
    \toprule
    & & & & & \multicolumn{9}{c|}{Stage 1} & \multicolumn{9}{c|}{Stage 2} & \\
    Method & & & Params & GFLOPs & NC & DAC & DDC & TLC & EP & TTC & LK & HC & EC & NC & DAC & DDC & TLC & EP & TTC & LK & HC & EC & \textbf{EPDMS} \\
    \midrule
    \multicolumn{24}{@{}l}{\emph{Test-time search.}} \\
    \grayref{TOAD {\tiny (on DrivoR, +134k SimScale)}} & \cite{toad} & \grayref{{\tiny arXiv'26}} & \grayref{--} & \grayref{--} & \grayref{98.9} & \grayref{98.2} & \grayref{99.4} & \grayref{100} & \grayref{74.6} & \grayref{98.9} & \grayref{94.0} & \grayref{97.6} & \grayref{66.7} & \grayref{93.6} & \grayref{94.0} & \grayref{97.5} & \grayref{98.8} & \grayref{74.1} & \grayref{92.0} & \grayref{57.1} & \grayref{98.0} & \grayref{47.3} & \grayref{56.3} \\
    \midrule
    \multicolumn{24}{@{}l}{\emph{Additional scorer model.}} \\
    \grayref{DriveFuture {\tiny (+GTRS-Dense scorer)}} & \cite{drivefuture} & \grayref{{\tiny arXiv'26}} & \grayref{--} & \grayref{--} & \grayref{99.8} & \grayref{99.8} & \grayref{100} & \grayref{99.6} & \grayref{85.7} & \grayref{99.8} & \grayref{98.7} & \grayref{97.6} & \grayref{66.2} & \grayref{90.6} & \grayref{87.5} & \grayref{94.1} & \grayref{99.1} & \grayref{84.6} & \grayref{88.8} & \grayref{58.3} & \grayref{93.5} & \grayref{45.6} & \grayref{55.5} \\
    \midrule
    \multicolumn{24}{@{}l}{\emph{Methods using 10$\times$ more training data.}} \\
    \grayref{RAP-DINO} & \cite{rap} & \grayref{{\tiny ICLR'26}} & \grayref{888M} & \grayref{4760} & \grayref{97.1} & \grayref{94.4} & \grayref{98.8} & \grayref{99.8} & \grayref{83.9} & \grayref{96.9} & \grayref{94.7} & \grayref{96.4} & \grayref{66.2} & \grayref{83.2} & \grayref{83.9} & \grayref{87.4} & \grayref{98.0} & \grayref{86.9} & \grayref{80.4} & \grayref{52.3} & \grayref{95.2} & \grayref{52.4} & \grayref{39.6} \\
    \midrule
    \multicolumn{24}{@{}l}{\emph{Imitation learning and generative planners.}} \\
    LTF & \cite{transfuser} & {\tiny TPAMI'23} & 56M & 27$^{\dagger}$ & 96.2 & 79.5 & 99.1 & 99.5 & 84.1 & 95.1 & 94.2 & 97.5 & 79.1 & 77.7 & 70.2 & 84.2 & 98.0 & 85.1 & 75.6 & 45.4 & 95.7 & 75.9 & 25.1 \\
    SUV & \cite{suv} & {\tiny arXiv'26} & 6B & -- & 96.9 & 94.2 & 99.3 & 99.6 & 84.1 & 95.6 & 96.7 & 97.8 & 79.6 & 82.7 & 74.2 & 85.9 & 98.4 & 86.0 & 78.9 & 47.2 & 95.9 & 69.1 & 36.9 \\
    \midrule
    \multicolumn{24}{@{}l}{\emph{Trajectory scoring methods.}} \\
    GTRS-D {\tiny (V2-99)} & \cite{gtrs} & {\tiny arXiv'25} & 81M & 404 & 98.9 & 96.2 & 99.4 & 99.3 & 72.9 & 98.9 & 95.1 & 96.9 & 39.1 & 91.2 & 89.4 & 94.4 & 98.8 & 69.5 & 90.0 & 54.3 & 94.0 & 48.7 & 45.0 \\
    GTRS-A {\tiny (V2-99)} & \cite{gtrs} & {\tiny arXiv'25} & 171M & 439 & 98.9 & 95.1 & 99.1 & 99.6 & 76.2 & 99.1 & 94.9 & 97.6 & 54.2 & 88.1 & 88.8 & 89.3 & 98.9 & 98.9 & 85.9 & 53.7 & 96.8 & 56.9 & 45.4 \\
    ZTRS {\tiny (V2-99)} & \cite{ztrs} & {\tiny ECCV'26} & 81M & 840 & 98.9 & 97.6 & 100 & 100 & 66.7 & 98.9 & 96.2 & 96.7 & 44.0 & 91.1 & 90.4 & 95.8 & 99.0 & 63.6 & 89.8 & 60.4 & 97.6 & 66.1 & 48.1 \\
    CLOVER & \cite{clover} & {\tiny arXiv'26} & -- & -- & 99.4 & 98.0 & 99.9 & 100 & 75.7 & 98.9 & 94.4 & 97.1 & 56.0 & 89.8 & 88.2 & 93.2 & 99.0 & 74.2 & 87.7 & 52.6 & 97.0 & 57.3 & 48.3 \\
    TEA {\tiny (on DrivoR)} & \cite{teaware} & {\tiny ECCV'26} & -- & -- & 98.9 & 94.9 & 99.1 & 100 & 75.1 & 98.9 & 93.9 & 97.5 & 74.4 & 91.9 & 91.4 & 96.1 & 99.3 & 74.6 & 87.5 & 56.0 & 97.0 & 78.5 & 51.8 \\
    \midrule
    \multicolumn{24}{@{}l}{\emph{Distillation from self-play or RL teachers.}} \\
    Gigapixel-DrivoR & \cite{rowe2026scaling} & {\tiny arXiv'26} & -- & -- & 99.4 & 95.8 & 99.4 & 99.8 & 68.1 & 99.6 & 91.8 & 97.6 & 49.8 & 93.7 & 92.9 & 96.0 & 98.9 & 62.6 & 90.7 & 60.2 & 98.2 & 58.8 & 50.1 \\
    DriveZero & \cite{drivezero} & {\tiny arXiv'26} & 338M & -- & 98.7 & 98.9 & 99.9 & 99.8 & 79.5 & 98.7 & 95.8 & 97.6 & 51.6 & 90.5 & 89.2 & 94.6 & 98.6 & 81.2 & 88.3 & 57.2 & 94.5 & 41.3 & 51.5 \\
    TerraTransfer++ & \cite{terratransfer} & {\tiny arXiv'26} & -- & -- & 98.9 & 100 & 100 & 99.6 & 84.9 & 98.4 & 97.8 & 97.8 & 70.2 & 94.0 & 90.2 & 93.6 & 98.0 & 85.2 & 87.2 & 62.5 & 95.4 & 53.8 & 59.4 \\
    \midrule
    \multicolumn{24}{@{}l}{\emph{Methods with extra SimScale data.}} \\
    SimScale {\tiny (+185k, V2-99)} & \cite{simscale} & {\tiny CVPR'26} & 81M & 404 & 99.6 & 99.2 & 99.9 & 100 & 69.6 & 99.6 & 95.8 & 95.6 & 28.4 & 94.5 & 94.2 & 95.8 & 99.2 & 75.8 & 92.8 & 60.1 & 96.1 & 43.2 & 53.2 \\
    DriveZero-Scale {\tiny (+237k)} & \cite{drivezero} & {\tiny arXiv'26} & 338M & -- & 98.7 & 99.3 & 100 & 99.3 & 76.5 & 98.4 & 95.3 & 97.1 & 44.4 & 94.6 & 95.6 & 97.7 & 98.4 & 76.2 & 92.7 & 59.9 & 96.1 & 44.0 & 57.1 \\
    TEA {\tiny (on DrivoR, +SimScale$^{\ddagger}$)} & \cite{teaware} & {\tiny ECCV'26} & -- & -- & 99.5 & 98.2 & 99.3 & 100 & 76.1 & 99.0 & 94.1 & 97.9 & 72.6 & 93.5 & 91.8 & 97.0 & 99.3 & 76.6 & 90.9 & 56.0 & 98.0 & 55.6 & 57.9 \\
    \midrule
    \multicolumn{24}{@{}l}{\emph{DrivoR and LoopDrive under each training set.}} \\
    DrivoR {\tiny (navtrain)} & \cite{drivor} & {\tiny CVPR'26} & 41M & 350 & 98.8 & 95.1 & 98.9 & 100 & 72.6 & 98.7 & 94.0 & 97.6 & 73.3 & 90.2 & 88.4 & 91.9 & 98.6 & 70.0 & 88.0 & 50.1 & 98.5 & 76.2 & 48.3 \\
    DrivoR {\tiny (+65k SimScale)} & \cite{drivor} & {\tiny CVPR'26} & 41M & 350 & 98.9 & 97.3 & 99.2 & 99.6 & 77.7 & 99.1 & 95.3 & 97.6 & 68.4 & 92.3 & 92.2 & 97.0 & 99.0 & 72.1 & 90.3 & 56.3 & 97.1 & 38.8 & 52.3 \\
    DrivoR {\tiny (+134k SimScale)} & \cite{drivor} & {\tiny CVPR'26} & 41M & 350 & 99.1 & 98.2 & 99.3 & 99.8 & 75.4 & 98.7 & 94.9 & 97.6 & 70.2 & 92.3 & 91.6 & 97.3 & 99.1 & 75.7 & 90.6 & 56.1 & 98.4 & 44.7 & 54.6 \\
    \rowcolor{oursrow} \textbf{LoopDrive} {\tiny (navtrain)} &  &  & 21M & 292 & 98.8 & 96.4 & 99.4 & 99.8 & 74.5 & 98.2 & 94.0 & 97.6 & 68.9 & 88.2 & 89.8 & 92.9 & 99.2 & 73.2 & 86.9 & 51.2 & 97.6 & 68.7 & 48.6 \\
    \rowcolor{oursrow} \textbf{LoopDrive} {\tiny (+65k SimScale)} &  &  & 21M & 292 & 97.3 & 97.1 & 99.9 & 99.3 & 83.2 & 96.4 & 96.7 & 97.6 & 71.1 & 92.4 & 88.3 & 94.7 & 99.0 & 79.7 & 89.9 & 57.0 & 95.8 & 38.9 & 52.8 \\
    \rowcolor{oursrow} \textbf{LoopDrive} {\tiny (+134k SimScale)} &  &  & 21M & 292 & 98.4 & 97.6 & 99.4 & 100 & 80.5 & 98.4 & 96.4 & 97.6 & 71.6 & 92.1 & 89.1 & 95.9 & 99.0 & 79.2 & 89.6 & 57.4 & 95.7 & 44.2 & 54.0 \\
    \bottomrule
    \end{tabular}%
    }
\end{table*}

\section{Expanded NAVSIM-v1 Results}
\label{sec:supp_navsim_v1}

Tab.~\ref{tab:supp_navsim_v1} extends \cref{tab:navsim_v1}(a) with further methods on \texttt{navtest}.
Methods that use test-time training or search, best-of-N selection with the ground-truth evaluator, ensembles, or $10\times$ more training data are shown in gray for reference, and our \textit{trainval} rows use the full 103k-sample training split that most methods call \textit{navtrain}.

With 21M parameters, LoopDrive is the smallest model among all methods that report their size, and it reaches 93.8 PDMS on this split.
Among non-reference methods, all that score higher (with or without SimScale) add supervision beyond the human driving logs: traffic-element pseudo-labels~\cite{teaware}, evaluator-selected pseudo-expert trajectories~\cite{clover}, encoders distilled from foundation models~\cite{condensedrive}, or privileged reinforcement-learning and self-play teachers~\cite{drivezero,terratransfer}.
Such supervision is orthogonal to looping and could be combined with LoopDrive.

\section{Expanded NAVSIM-v2 Results}
\label{sec:supp_navsim_v2}

Tab.~\ref{tab:supp_navsim_v2} extends \cref{tab:navsim_v2} on \texttt{navhard-two-stage}, grouping methods by approach.
We include only results computed after the official metric fix, as stated by the authors, evident from their post-fix baseline rows, or re-evaluated by DrivoR~\cite{drivor}.

Among all methods that report their size, LoopDrive has the fewest parameters (21M).
Without extra data, it reaches 48.6 EPDMS; every method not shown in gray that scores higher uses an additional teacher or labels, either self-play or reinforcement-learning teachers~\cite{rowe2026scaling,drivezero,terratransfer} or traffic-element pseudo-labels on top of DrivoR~\cite{teaware}.
These methods change how the planner is supervised, not its architecture, so they apply to LoopDrive as well.

\begin{figure}[t]
  \centering
  \includegraphics[width=\linewidth]{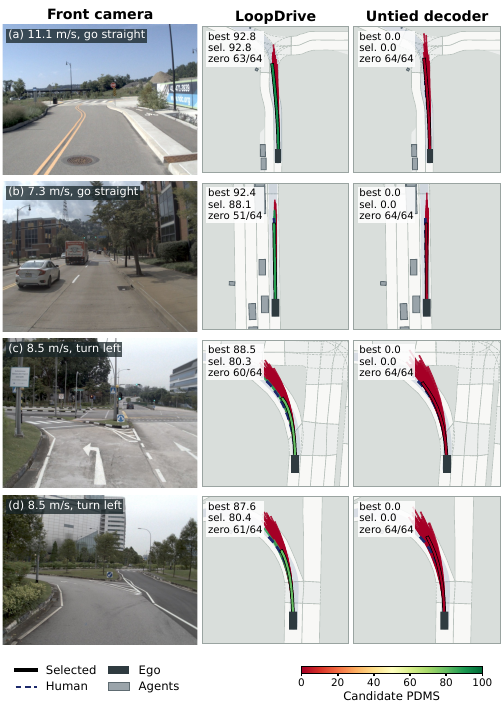}
  \caption{\textbf{Hard navval scenes.}
  Candidates are colored by PDMS; the bold line is the scorer's selection.
  Every candidate of the untied decoder scores 0, while LoopDrive keeps a few candidates that stay on the road.}
  \label{fig:supp_candidates}
\end{figure}

\section{Candidate Pools Before Scoring}
\label{sec:supp_candidates}

In \cref{tab:ablation}(a), also looping the trajectory decoder raises PDMS from 91.0 to 91.5.
To see how the candidates change, we score all 64 candidates per navval scene of LoopDrive and of the variant with an untied decoder, scored by the PDM evaluator.

As shown in Tab.~\ref{tab:supp_candidates}, the looped decoder does not raise the ceiling of the pool: its best candidate scores slightly lower on average (97.4 vs.\ 97.6), and the top-five mean is the same.
Instead, it removes bad candidates: fewer score zero (13.4\% vs.\ 14.6\%), and fewer scenes have no candidate above 50 (51 vs.\ 69).
The scorer thus chooses from a cleaner pool.

The difference is largest in hard scenes, mostly narrow roads and curves, where one pool contains a good candidate and the other none; nearly all zero-score candidates there leave the drivable area.
In the four examples of \cref{fig:supp_candidates}, every candidate of the untied decoder fails the drivable-area check, on straight roads (a, b) as well as in curves (c, d), whereas the looped decoder keeps a few that stay inside the drivable area, and the scorer selects one of them.\looseness=-1

\begin{table}[t]
  \centering
  \small
  \setlength{\tabcolsep}{4pt}
  \caption{\textbf{Candidate pools before the scorer} on navval (64 candidates per scene).
  Both models use the looped encoder and differ only in the trajectory decoder.}
  \label{tab:supp_candidates}
  \begin{tabular}{@{}lcc@{}}
    \toprule
    & LoopDrive & Untied decoder \\
    \midrule
    \multicolumn{3}{@{}l}{\textit{PDMS per scene, averaged over scenes}} \\
    Selected candidate & 91.5 & 91.0 \\
    Best candidate & 97.4 & 97.6 \\
    Mean of top 5 & 96.3 & 96.3 \\
    Mean of all candidates & 78.7 & 77.9 \\
    \midrule
    Zero-score candidates (\%) & 13.4 & 14.6 \\
    Scenes with no candidate above 50 & 51 & 69 \\
    \bottomrule
  \end{tabular}
\end{table}

\begin{table*}[t]
  \centering
  \small
  \setlength{\tabcolsep}{4pt}
  \caption{\textbf{Four versions of LoopDrive from one training run.}
  All versions have 21M parameters and use 8 decoder loops; they differ in the number of encoder block applications $K_{\text{enc}}$.
  NAVSIM-v1: PDMS on \texttt{navtest}; NAVSIM-v2: EPDMS on \texttt{navhard-two-stage}.}
  \label{tab:supp_sizes}
  \begin{tabular}{@{}lcc|cccc|ccc@{}}
    \toprule
    & & & \multicolumn{4}{c|}{NAVSIM-v1} & \multicolumn{3}{c}{NAVSIM-v2} \\
    Version & $K_{\text{enc}}$ & GFLOPs & navtrain & trainval & +65k & +134k & navtrain & +65k & +134k \\
    \midrule
    LoopDrive-S   & 8  & 234.9     & 92.7 & 93.8 & 93.9 & 94.1 & 48.0 & 51.1 & 53.0 \\
    \rowcolor{oursrow} LoopDrive & 10 & 292.4 & 93.0 & 93.8 & 94.2 & \textbf{94.4} & \textbf{48.6} & 52.8 & 54.0 \\
    LoopDrive-L   & 12 & 350.0     & \textbf{93.1} & \textbf{94.0} & \textbf{94.4} & \textbf{94.4} & 48.4 & 52.6 & 54.2 \\
    LoopDrive-Max & 15 & 436.3 & \textbf{93.1} & \textbf{94.0} & 94.3 & \textbf{94.4} & 48.0 & \textbf{53.2} & \textbf{54.5} \\
    \bottomrule
  \end{tabular}
\end{table*}

\section{Training Length on NAVSIM-v2}
\label{sec:supp_training_length}

DrivoR~\cite{drivor} trains for 10 epochs on navtrain and 30 with SimScale data, noting that EPDMS drops with longer training.
LoopDrive trains for 20 and 60 epochs, respectively, for two reasons.

\begin{table}[t]
  \centering
  \caption{\textbf{Longer training on navval} (PDMS). Each model is evaluated after 10 and 20 epochs of training. LoopDrive is highlighted; other rows are the variants of \cref{tab:ablation}.}
  \label{tab:supp_epochs}
  \footnotesize
  \setlength{\tabcolsep}{3.2pt}
  \begin{tabular}{ccccc|c|cc}
    \toprule
    \multicolumn{3}{c}{Looped} & Var. & Int. & & \multicolumn{2}{c}{Epochs} \\
    \cmidrule(lr){1-3}\cmidrule(l){7-8}
    Enc. & Traj. & Scorer & counts & cond. & Encoder & 10 & 20 \\
    \midrule
    \rowcolor{oursrow} $\checkmark$ & $\checkmark$ &              & $\checkmark$ & $\checkmark$ & LoRA & 89.8 & \textbf{91.5} \\
    \midrule
    $\checkmark$ &              &              & $\checkmark$ & $\checkmark$ & LoRA & 90.1 & 91.0 \\
    $\checkmark$ & $\checkmark$ & $\checkmark$ & $\checkmark$ & $\checkmark$ & LoRA & 89.7 & 90.9 \\
    $\checkmark$ & $\checkmark$ &              &              & $\checkmark$ & LoRA & 89.9 & 91.0 \\
    $\checkmark$ & $\checkmark$ &              & $\checkmark$ &              & LoRA & 89.2 & 90.3 \\
    $\checkmark$ & $\checkmark$ &              & $\checkmark$ & $\checkmark$ & Frozen & 84.6 & 86.3 \\
    $\checkmark$ & $\checkmark$ &              & $\checkmark$ & $\checkmark$ & Full & 89.1 & 89.5 \\
    \bottomrule
  \end{tabular}
\end{table}

\noindent\textbf{LoopDrive still improves after 10 epochs.}
From 10 to 20 epochs, LoopDrive rises from 89.8 to 91.5 PDMS on navval (Tab.~\ref{tab:supp_epochs}).
Since the step counts are sampled during training, each setting is trained only in a fraction of the updates, so LoopDrive needs more epochs.
Accordingly, it gains more from longer training than the variant with fixed step counts (1.7 vs.\ 1.1 PDMS).

\begin{figure}[t]
  \centering
  \includegraphics[width=\linewidth]{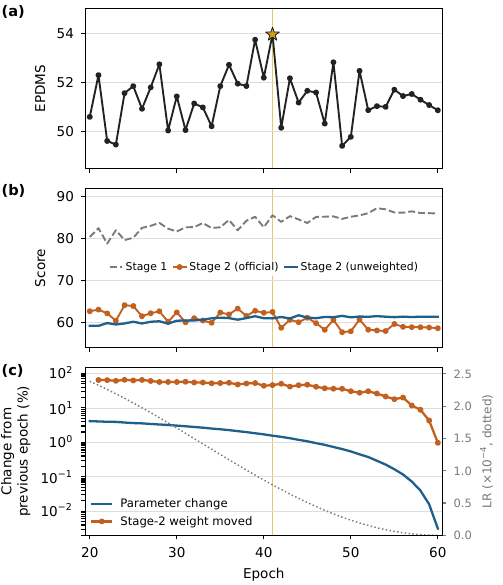}
  \caption{\textbf{Per-epoch \texttt{navhard-two-stage} evaluation} with 134k SimScale samples. (a)~EPDMS; the star marks the best epoch. (b)~Stage-1 score and Stage-2 score with and without the official weights. (c)~Relative parameter change and share of Stage-2 weight moved between consecutive epochs; dotted: learning rate.}
  \label{fig:supp_epoch_swing}
\end{figure}

\begin{table}[t]
  \centering
  \caption{\textbf{Paired comparison on \texttt{navhard-two-stage}} with 134k SimScale samples.
  Stage~2 is the weighted Stage-2 score.
  The EPDMS difference is split into three terms that sum to the total.}
  \label{tab:supp_paired}
  \small
  \setlength{\tabcolsep}{4pt}
  \begin{tabular}{lccc}
    \toprule
    & Stage 1 & Stage 2 & EPDMS \\
    \midrule
    DrivoR & 84.2 & \textbf{64.6} & \textbf{54.6} \\
    LoopDrive & \textbf{85.5} & 62.6 & 54.0 \\
    \midrule
    \multicolumn{3}{l}{\emph{EPDMS difference (LoopDrive $-$ DrivoR)}} & \\
    \multicolumn{3}{l}{\quad Stage-1 scores} & $+1.1$ \\
    \multicolumn{3}{l}{\quad Stage-2 scores of the same scenes} & $0.0$ \\
    \multicolumn{3}{l}{\quad Stage-2 weights} & $-1.7$ \\
    \midrule
    \multicolumn{3}{l}{Total} & $-0.6$ \\
    \bottomrule
  \end{tabular}
\end{table}

\noindent\textbf{Why EPDMS fluctuates.}
The \texttt{navhard-two-stage} split scores each scene in two stages: Stage~1 scores the planned trajectory in the original scene, and Stage~2 scores it again in several continuations that start from different positions (\cref{sec:supp_metrics}).
The Stage-2 score is a weighted average over these continuations, and the weight decays with the distance $d$ from the Stage-1 endpoint to the start of the continuation as $\exp(-d^2/0.2)$.
Each scene is therefore scored mainly by its nearest continuation, and a small shift of the Stage-1 endpoints moves the weight to other continuations.
\cref{fig:supp_epoch_swing} follows one 60-epoch run with 134k SimScale samples, evaluated after every epoch from epoch 20.
Up to epoch 50, 30--65\% of the Stage-2 weight moves between consecutive epochs, although the parameters change by only 0.5--4\% (Fig.~\ref{fig:supp_epoch_swing}c).
EPDMS changes by 1.2 points per epoch on average and by up to 3.8 points (Fig.~\ref{fig:supp_epoch_swing}a), whereas the unweighted Stage-2 score rises smoothly from 59.3 to 61.4 and the Stage-1 score rises from 80.4 to about 86 (Fig.~\ref{fig:supp_epoch_swing}b).
The weight stops moving only when the learning rate approaches zero in the last epochs.
This may also explain why DrivoR observes EPDMS dropping with longer training: the weights move, while the Stage-1 and unweighted Stage-2 scores do not drop.
We therefore evaluate the checkpoints of the later epochs and report the best one.
The fluctuation is not specific to LoopDrive: we observe the same fluctuation when retraining DrivoR with its released recipe.

\section{Gap to DrivoR on NAVSIM-v2}
\label{sec:supp_paired}

With 134k SimScale samples, LoopDrive reaches 54.0 EPDMS and DrivoR 54.6 (\cref{tab:navsim_v2}).
We compare the two scene by scene on \texttt{navhard-\allowbreak two-\allowbreak stage}, using the released DrivoR checkpoint, and split the difference into three terms that sum to the total (Tab.~\ref{tab:supp_paired}).
LoopDrive scores higher in Stage~1 ($+1.1$).
On the same Stage-2 scenes, the two models are on par ($0.0$): LoopDrive makes more progress but leaves the drivable area more often.
The gap comes from the Stage-2 weights ($-1.7$): as explained in \cref{sec:supp_training_length}, the two models end Stage~1 at different points, so different continuations are weighted for each model, and this outweighs the better Stage~1.

\section{One Training Run, Four Model Sizes}
\label{sec:supp_sizes}

Since LoopDrive is trained with sampled loop counts, a trained model can run with a different number of encoder loops at inference.
This gives four versions from each training run: LoopDrive-S, LoopDrive, LoopDrive-L, and LoopDrive-Max apply the encoder blocks 8, 10, 12, and 15 times, all within the training range, with 8 decoder loops.
They share the same 21M parameters and differ only in compute.
For each version, we select the best checkpoint of the same run.

On NAVSIM-v1, more loops help up to 12: LoopDrive-L gains up to 0.2 PDMS for 20\% more compute, and 15 loops add nothing further (Tab.~\ref{tab:supp_sizes}).
LoopDrive-S saves 20\% of the compute at a cost of at most 0.3 PDMS.
On NAVSIM-v2, LoopDrive is the best with navtrain only; with SimScale data, LoopDrive-Max scores highest, at 49\% more compute.
We therefore use 10 loops by default, which balances accuracy and compute, while a single training run can trade compute for accuracy without retraining.

\section{Future Work}
\label{sec:supp_future}

As discussed in \cref{sec:con}, selective looping could be extended to other driving architectures and to temporal inputs and additional sensor modalities.
LoopDrive also opens a direction that fixed-depth planners do not have.
Since one model runs with different loop counts (\cref{sec:supp_sizes}), it could choose the loop count per scene, using few loops in simple scenes and more in complex ones, similar to fast and slow thinking.
In a preliminary analysis, choosing the best loop count for each scene would clearly improve over any fixed count, but the best count does not simply follow scene difficulty, and simple signals such as the Stage-1 score do not predict it.
Learning to estimate how much computation a scene needs is therefore a promising next step.

\end{document}